\documentclass[letterpaper]{article} 
\usepackage{aaai2027}  
\usepackage[hyphens]{url}  
\usepackage{graphicx} 
\usepackage{natbib}  
\usepackage{caption} 
\usepackage{algorithm}
\usepackage{algorithmic}

\usepackage{newfloat}
\usepackage{listings}
\DeclareCaptionStyle{ruled}{labelfont=normalfont,labelsep=colon,strut=off} 
\floatstyle{ruled}
\newfloat{listing}{tb}{lst}{}
\floatname{listing}{Listing}

\usepackage{booktabs}

\usepackage{booktabs}       
\usepackage{amsfonts}       
\usepackage{nicefrac}       
\usepackage{microtype}      
\usepackage{xcolor}         

\usepackage{amsmath}
\usepackage{amssymb}
\usepackage{mathtools}
\usepackage{amsthm}
\usepackage{algorithmic}
\usepackage{array}
\usepackage{caption}
\usepackage{subcaption}
\usepackage{textcomp}
\usepackage{verbatim}
\usepackage{siunitx}      

\newtheorem{theorem}{Theorem}

\newtheorem{lemma}[theorem]{Lemma}
\newtheorem{corollary}[theorem]{Corollary}
\theoremstyle{definition}
\newtheorem{definition}[theorem]{Definition}

\theoremstyle{remark}

\newcommand{\xv}{\mathbf{x}}

\newcommand{\zv}{\mathbf{z}}
\newcommand{\av}{\mathbf{a}}

\newcommand{\gv}{\mathbf{g}}
\newcommand{\uv}{\mathbf{u}}

\newcommand{\wv}{\mathbf{w}}
\newcommand{\thetav}{\boldsymbol{\theta}}

\newcommand{\Av}{\mathbf{A}}

\newcommand{\Comment}[1]{\hfill//~#1}

\usepackage{stmaryrd}
\usepackage{booktabs}
\usepackage{pifont}
\usepackage{tikz}
\usepackage{enumitem}

\usepackage{multirow}

\usepackage{makecell}

\usepackage{dsfont} 

\title{End-to-End Secure Aggregation for Lightweight \textsc{signSGD} Federated Learning}
\author{
    Hyeong-Gun Joo\textsuperscript{\rm 1},
    Songnam Hong\textsuperscript{\rm 1},
    Seunghwan Lee\textsuperscript{\rm 1},
    Jaesang Noh\textsuperscript{\rm 1},
    Dong-Joon Shin\textsuperscript{\rm 1}\corresponding
}
\affiliations{
    \textsuperscript{\rm 1}Department of Electronic Engineering, Hanyang University, Seoul, South Korea\\
    \{yangpablue, snhong, kr3951, darkelzm, djshin\}@hanyang.ac.kr

}

\begin{document}

\maketitle

\begin{abstract}
Sign-based federated learning (FL) reduces uplink communication to one bit per parameter, but raw sign transmission still leaks sensitive information. We study secure aggregation for \textsc{signSGD}, where the target evaluation function is a nonlinear majority-vote (MV) polynomial rather than a linear sum. We propose an end-to-end framework that directly evaluates the MV polynomial, revealing only the final aggregated sign while hiding all intermediate values. Under an honest-majority assumption, the framework guarantees information-theoretic privacy against semi-honest adversaries. Moreover, by leveraging MDS-code-based decoding, it ensures exact recovery of the MV result under simultaneous user dropouts and corrupted share submissions within the designed decoding threshold. We also propose a hierarchical secure multiplication architecture, such that the proposed design enables single-round online execution with a tunable trade-off between offline storage and robustness. Compared with prior methods specialized for sign-based FL, it reduces per-user online communication by 87.2--97.4\% depending on the privacy threshold and the online interaction depth from six rounds to one, while preserving the target MV output.
\end{abstract}


\section{Introduction}
\label{sec:intro}

Federated learning (FL) enables collaborative model training across distributed devices without sharing raw data~\citep{Mcmahan2017,Li2020survey,lim2020federated,kwon2023tighter}. In cross-device FL, uplink communication is often a major bottleneck, as intermittently connected clients typically operate under tight per-round communication budgets. Under such constraints, transmitting full-precision gradients can be prohibitively expensive, and even multi-bit compression may remain costly for modern models. This makes highly communication-efficient methods such as \textsc{signSGD}~\citep{bernstein2018signsgd} particularly attractive, since they reduce each local update from full-precision values to a single bit~\citep{bernstein2018signsgd,Sei14,Ber19,Park2023ISIT,jin2024sign,Joo2025}. 
However, communication compression alone does not guarantee privacy, because individual gradient signs may still leak sensitive information. Gradient inversion built on a magnitude-invariant cosine-similarity objective~\citep{Geiping2020} exploits only the direction of the update, of which the sign vector is precisely the coordinate-wise encoding, and feature-leakage attacks~\citep{melis2019exploiting} rely on the support pattern of updates, which survives 1-bit quantization unchanged. This raises a key challenge for secure sign-based FL: the protocol should reveal only the final majority-vote (MV) result while hiding individual sign updates and all intermediate values throughout the aggregation pipeline.

Existing secure aggregation protocols based on masking~\citep{bonawitz2017practical,bell2020secure,so2021turbo,karthikeyan2025opa} are designed for linear aggregation. 
When applied to sign-based FL, they reveal the aggregated sum rather than only the final MV result, and an attacker, who thereby learns by how many votes the decision was reached, faces far fewer candidate combinations of individual sign updates, sharpening gradient inversion attacks~\citep{zhu2019deep,Geiping2020}.
Homomorphic-encryption-based approaches~\citep{Cheon2017,Zhang2020,Fang2021} lift the linearity restriction in principle, but their computational cost is incompatible with lightweight aggregation that must run at every round.
Differential privacy methods such as DP-\textsc{signSGD}~\citep{lyu2021dp} protect a different quantity through noise injection, whereas our goal is to preserve the \emph{exact} MV output without noise.

More fundamentally, most existing secure aggregation protocols are primarily designed for \emph{linear} statistics and are therefore not aligned with the nonlinear aggregation rule used in sign-based FL. While generic MPC techniques can, in principle, evaluate nonlinear functions such as MV, they are not well suited to the communication and deployment constraints of FL. In particular, practical FL systems typically rely on server-mediated communication, cannot afford rich multi-round interaction among clients, and require that intermediate values remain hidden throughout the protocol. Under these constraints, naively adapting generic MPC incurs substantial interaction overhead, while linear-aggregation-based secure protocols expose intermediate statistics beyond those revealed by the final MV output.
 
Among prior works on secure aggregation for sign-based FL, Hi-SAFE~\citep{Hyeong-Gun} is the closest baseline, showing that secure MV aggregation can be realized through polynomial evaluation. However, it rests on computational security assumptions, requires multiple sequential online rounds, and offers no handling of dropouts and/or corrupted shares. These three gaps directly motivate the design goals of this work.

\begin{figure}[t]
\centering
\includegraphics[width=0.485\textwidth]{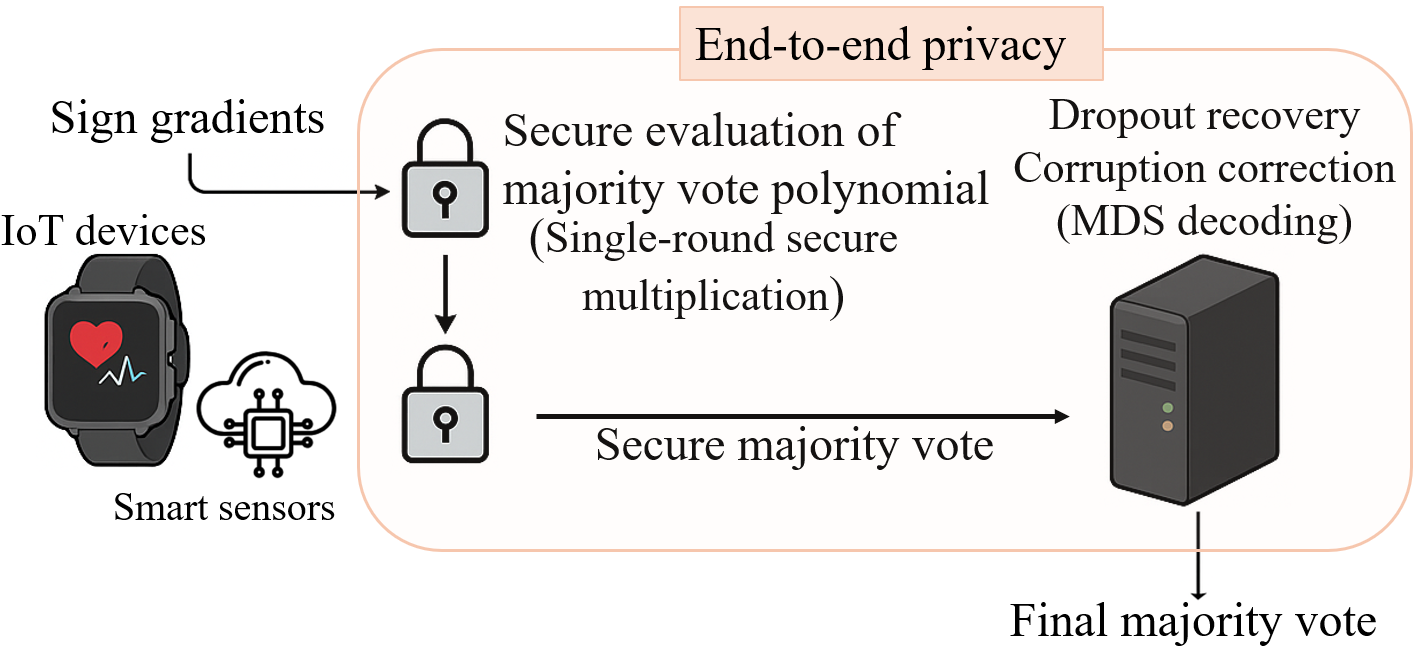}
\caption{Overview of the proposed secure aggregation framework for sign-based FL.}
\label{fig:framework_overview}
\end{figure}

\paragraph*{Contributions.}
\label{sec:contributions}
This paper addresses a fundamental mismatch between existing secure aggregation protocols and the nonlinear decision rules used in sign-based FL. While prior methods are designed for linear aggregation, they are not well aligned with the nonlinear MV operation underlying sign-based FL, leading to inefficiency or information leakage when implemented using generic cryptographic tools.
Figure~\ref{fig:framework_overview} illustrates the overall framework.
The main contributions are as follows:

\textbf{(1) End-to-end secure aggregation for nonlinear majority-vote computation.}
We propose a novel end-to-end framework that directly evaluates MV polynomials over secret-shared sign gradients, revealing only the final aggregated sign while keeping all intermediate values hidden throughout the pipeline. Unlike existing approaches that expose linear aggregates or rely on generic secure computation, the proposed method is tailored to nonlinear aggregation and provides information-theoretic privacy under an honest-majority assumption.

\textbf{(2) Hierarchical single-round secure multiplication for efficient nonlinear aggregation.}
We develop a hierarchical $N$-input secure multiplication architecture for single-round evaluation of MV polynomials, with a tunable group size $K$ providing an explicit trade-off among offline storage, latency, and robustness. The proposed design unifies standard DN and $N$-BTE as special cases while achieving substantial practical gains, reducing per-user online communication by 87.2\% to 97.4\% across the feasible thresholds and the online interaction depth from six rounds to one.

\textbf{(3) Robust and exact aggregation against dropouts and corrupted share submissions.}
We further introduce an MDS-code-based decoding mechanism that enables exact recovery of the MV result under simultaneous user dropouts and corrupted share submissions within the designed decoding region. Rather than improving robustness by increasing the number of participating clients, which raises communication cost and latency, the proposed method introduces coding redundancy at the aggregation level. As a result, it achieves robustness without additional participation overhead and preserves the target MV output within the decoding threshold, yielding an accuracy gain of up to 23.43 percentage points over conventional methods.
\section{Related Work}
\label{sec:related}

\paragraph{General-purpose privacy-preserving aggregation.}
Existing approaches fall into three broad families, none of which is aligned
with the output semantics of sign-based FL. Masking-based
protocols~\citep{bonawitz2017practical,so2021turbo,karthikeyan2025opa} form
the basis of most practical secure aggregation systems and are highly
effective when the target functionality is a linear statistic such as a sum
or an average. Their design goal, however, is to hide a linear aggregate
rather than to securely evaluate a nonlinear decision rule, so in sign-based
FL they reveal the aggregated sum and hence the exact vote margin, which is
strictly more than the final MV decision. Differential privacy
approaches~\citep{Truex2019a,Byrd2020,lyu2021dp} provide formal
distributional guarantees, but the injected noise trades accuracy for
privacy, whereas we preserve the exact MV output without noise, so the
two approaches protect different quantities and are complementary.
Homomorphic encryption~\citep{Cheon2017,Zhang2020,Fang2021,Ma2022} and
generic MPC can process nonlinear functions in principle, but their
computational and interaction costs remain prohibitive for lightweight
iterative FL, which is server-mediated, cannot afford rich multi-round
peer-to-peer interaction, and must evaluate the aggregation rule at
every round.

\paragraph{Secure aggregation for sign-based FL.}
In sign-based FL, the cryptographic objective is to reveal only the final MV
decision while concealing individual sign updates and all intermediate
values. Hi-SAFE~\citep{Hyeong-Gun} is the closest prior work and shows that
MV-oriented secure aggregation can be realized through polynomial evaluation.
It relies on Beaver-triple-based multiplication under computational security
assumptions, incurs logarithmically many sequential online rounds, and does
not incorporate a correction mechanism for dropouts or corrupted shares. Our
framework instead targets an honest-majority setting and combines
information-theoretic privacy against semi-honest adversaries with explicit
robustness guarantees within an MDS-code decoding region.
Coding redundancy has been applied to sign-based FL before.
Election Coding~\citep{sohn2020election} protects the majority vote against
Byzantine workers with coded votes but reveals the votes to the server, and
DReS-FL~\citep{shao2022dres} combines Lagrange coded computing with secret
sharing for dropout-resilient training of polynomial models. Neither reveals
only the MV output, and neither targets single-round secure multiplication.
Relative to these works our contribution is the hierarchical secure
multiplication itself and the share-fault model in which decoding corrects
errors and erasures of submitted shares.

\paragraph{Secure multi-input multiplication primitives.}
At the cryptographic layer, DN multiplication~\citep{damgaard2007scalable}
provides information-theoretic security under an honest-majority setting but requires
sequential online interaction, while $N$-BTE~\citep{Ohata2020} reduces online
rounds at the cost of offline storage that grows exponentially with the
number of inputs. Rather than using either primitive in isolation, our
hierarchical construction extends DN to a grouped architecture and combines
it with across-group BTE aggregation, yielding a tunable trade-off among
online latency, offline storage, and robust decoding capability. A
detailed comparison is provided in Appendix~\ref{sec:existing_secureAGG}. 

\section{System Model and Preliminaries}
\label{sec:preliminarie}

\subsection{System Model and Threat Model}
\label{sec:threat_model}

We consider a synchronous FL system with $n$ active users and a central server. At each round, user $i$ computes a sign gradient $\gv_i \in \{-1,+1\}^d$ and participates in secure aggregation. Let $\xv=\sum_{i=1}^n \gv_i \in \mathbb{F}_p^d$ denote the aggregated sign vector. The server reconstructs the final MV result $\tilde{\gv}=F(\xv)=\mathrm{sign}\bigl(\sum_{i=1}^n \gv_i\bigr)$ with MV polynomial $F$ and broadcasts it for the next update, while raw gradients and intermediate values remain hidden from the server and other users. 

We require the secure aggregation protocol to provide the following
guarantees.

\begin{itemize}[leftmargin=0.5em]
\item \textbf{Threat model and privacy guarantee.} Up to $t$ semi-honest
parties follow the protocol while attempting to infer private inputs.
Privacy is information-theoretic under the honest-majority condition
$t<n/2$. This is a non-collusion assumption on the parties, which is
distinct from the majority of correct votes that the MV rule needs for
learning. It is the standard assumption for information-theoretic MPC and
gives unconditional protection without computational hardness assumptions.

\item \textbf{Corruption-resilience guarantee.} Up to $e$ users may submit
shares inconsistent with the underlying codeword, referred to as corrupted
shares or, in coding-theoretic terms, errors, whether caused by a user
altering its submitted shares after the sharing phase or by transmission
faults. Faults in the input-sharing phase itself, such as a user
distributing inconsistent shares, are outside this guarantee and are
discussed in Section~\ref{sec:conclusion}. Share-level corruption
is distinct from input-level poisoning, in which a misbehaving client
flips its own local sign before sharing. The latter produces a valid codeword, so it lies outside the scope of coding-based correction, and its influence is bounded by the one-user-one-vote structure of the majority rule under an honest majority.

\item \textbf{Dropout-resilience guarantee.} Up to $s$ users may fail to
submit shares after the sharing phase, corresponding to erasures at known
locations. The protocol must recover the exact MV result over all $n$
inputs despite the missing shares.
\end{itemize}

Our contribution is semi-honest privacy with decoding-threshold robustness, rather than full malicious security. The goal is to achieve the privacy guarantee $t$ together with exact MV reconstruction under any corruptions
and dropouts satisfying $2e+s \le d_{\min}-1$, where $d_{\min}$ is the minimum distance of the MDS code underlying the robust openings. A higher $t$ raises the degree of the opened sharings and thus reduces $d_{\min}$,
a trade-off characterized in Section~\ref{sec:dropout_resilience}. The two guarantees are compatible, since corrupting a share does not enlarge the
sender's view in the single-round online phase (Appendix~\ref{appendix:security_prelim}).

\subsection{Majority-Vote Polynomials}
\label{sec:mv_poly}

Let $p$ be the smallest prime greater than $n$ (the number of active users), and let $\xv=\sum_{i=1}^{n}\gv_i \in \mathbb{F}_p^d$ denote the aggregated sign vector, where $\gv_i \in \{-1,+1\}^d$ is the local gradient sign of
user~$i$. Since the majority vote is applied independently to each coordinate, it suffices to construct a scalar polynomial $F$ and apply it coordinate-wise as $F(\xv)=\bigl(F(x^{(1)}),\dots,F(x^{(d)})\bigr)$.

The construction rests on Fermat's little theorem. For a prime $p$ and any $a \not\equiv 0 \pmod{p}$, we have $a^{p-1} \equiv 1 \pmod{p}$, which yields the finite-field indicator function
\begin{equation}
\mathds{1}_{\{x=a\}} = 1-(x-a)^{p-1}\!\!\!\! \pmod{p}
=
\begin{cases}
1,\!\!&x = a,\\
0,\!\!&\text{otherwise}.
\end{cases}
\label{eq:indicator}
\end{equation}
Summing the indicator over every realizable aggregate value, weighted by its
sign, gives the coordinate-wise MV polynomial~\citep{Hyeong-Gun}
\begin{equation}
F(x) = \!\!\!\!\!\!\!\!\!\!\sum_{\;\ m\in\{-n,-n+2,\dots,n\}}\!\!\!\!\!\!\!\!\!\!\!\!\!\!\!
\mathrm{sign}(m)\bigl[1-(x-m)^{p-1}\bigr]\!\!\!\! \pmod{p},
\label{eq:MV_poly}
\end{equation}
where $\mathrm{sign}(0)$ follows a tie-breaking rule detailed in
Appendix~\ref{MV polynomials}. For any realized aggregate coordinate
$x=\sum_{i=1}^n g_i^{(k)}$, only the term with $m=x$ survives, yielding
$F(x)=\mathrm{sign}(x)$. For example, with $n=3$ users and $p=5$, expanding
Eq.~\eqref{eq:MV_poly} gives $F(x)=2x^3+4x \pmod{5}$, which maps the
realizable aggregates $x \in \{-3,-1,1,3\}$ to $\mathrm{sign}(x)$ exactly.
Precomputed polynomials for other values of $n$ and tie-breaking policies
are listed in Table~\ref{table:majority_vote} in
Appendix~\ref{MV polynomials}.

Once $n$ and the tie-breaking policy are fixed, the coefficients of $F$ are
public and can be precomputed offline. The remaining task is to evaluate
$F$ on the secret-shared aggregate without revealing the aggregate itself or
any intermediate value, and Section~\ref{sec:proposed_methods} presents a
secure multiplication framework that accomplishes this evaluation in a
single online round.

\section{Proposed Secure Aggregation Framework} 
\label{sec:proposed_methods}

This section presents an integrated framework for efficient and
information-theoretically secure evaluation of MV polynomials in FL, revealing
only the final aggregated sign to the server. Unlike Hi-SAFE~\citep{Hyeong-Gun},
which relies on preprocessed Beaver triples and incurs multi-round online latency,
the proposed framework introduces a hierarchical secure multiplication, which
partitions the $N$ inputs into $g$ groups and applies in-group DN multiplication
followed by across-group $g$-input BTE aggregation. This construction achieves \textbf{single-round online execution}
with an explicit trade-off between across-group storage ($O(2^g)$ with
$g=\lceil N/K\rceil$) and robustness constraints ($t<n/K$), yielding a practical
design for low-latency secure aggregation in sign-based FL.

\subsection{Hierarchical Single-Round Secure Multiplication}
\label{sec:hierarchical_nary}

We propose a hierarchical single-round secure $N$-input multiplication framework tailored for low-latency sign-based FL systems.
The $N$ inputs are processed through two structured layers:
(i) an \emph{in-group DN multiplication} that computes each group's product via a single masked opening, and
(ii) an \emph{across-group $g$-input BTE} that aggregates all group outputs without additional openings using precomputed subset masks.
This organization achieves \textbf{single-round online latency}, while shifting all exponential cost to the offline preprocessing phase.

\subsubsection{Hierarchical Secure $N$-input Multiplication}
\label{sec:hierarchical_two_layer}

The hierarchical secure multiplication partitions the $N$ inputs into $g=\lceil N/K\rceil$ groups of size at most $K$.
It applies \emph{in-group DN multiplication} (one masked opening per group) per group, followed by an \emph{across-group $g$-input BTE} that combines the $g$ group outputs without any additional openings.
The feasibility condition is 
$t < \min\!\Big(\tfrac{n}{2},\, \tfrac{n}{K}\Big)$,
where $t$ is the maximum number of colluding semi-honest parties, $t<\tfrac{n}{2}$ enables honest-majority DN preprocessing, and $t<\tfrac{n}{K}$ guarantees secure openings of degree-$Kt$ sharings.

\paragraph*{Offline preparation (in-group; input-independent; $t<n/2$).}
For each group $j\in[g]$ with $K_j\le K$, sample a random mask $\av_j$ and generate a double sharing
\[
([\av_j]_t,\;[\Av_j]_{K_j t}) \quad \text{with } \av_j=\Av_j,
\]
where $[N]:=\{1,2,\dots,N\}$, $[\cdot]_t$ and $[\cdot]_{K_j t}$ denote degree-$t$ and degree-$K_j t$ Shamir sharings, respectively. The value $[\av_j]_t$ serves as the base mask for both Layer~1 and the across-group aggregation.

\paragraph*{Offline preparation (across-group; input-independent; $t<n/2$).}
Using the base masks $\{[\av_j]_t\}_{j=1}^{g}$, construct all subset products
\begin{equation}
[\av_I]_t=\prod_{j\in I}[\av_j]_t
\quad\text{for all } I\subseteq[g],\ |I|\ge2,
\label{eq:subset product}
\end{equation}
via DN multiplication followed by degree reduction.
For the Layer~2 sum we use the conventions $[\av_{\emptyset}]_t:=[1]_t$, which is locally computable, and $[\av_{\{j\}}]_t:=[\av_j]_t$, so that the sum ranges over all $I\subseteq[g]$.
This requires $2^g-g-1$ DN multiplications and stores $O(2^g)$ degree-$t$ sharings, in addition to the $g$ double sharings $([\av_j]_t,[\Av_j]_{K_j t})$ from the in-group preparation, which contribute two field elements per group to the offline storage.
\paragraph*{Layer~1: In-group DN multiplication (one opening per group).}
For each group $j$ in parallel, compute the local product
\[
[\wv_j]_{K_j t}\leftarrow \prod_{i\in\mathrm{Group}_j}[\xv_i]_t,
\]
and perform a masked opening:
\[
\uv_j \leftarrow \textsc{Open}\bigl([\wv_j]_{K_j t}+[\Av_j]_{K_j t}\bigr),
\qquad (K_j t<n).
\]
Since $\uv_j=\wv_j+\av_j$ is public, we have $\wv_j=\uv_j-\av_j$.

\paragraph*{Layer~2: Across-group $g$-input BTE (no openings).}
Given the public values $\{\uv_j\}_{j=1}^{g}$ and the preprocessed subset masks $\{[\av_I]_t\}$, all parties locally compute
\[
[\zv]_t
\;=\;
\sum_{I\subseteq[g]}
(-1)^{|I|}\Bigl(\prod_{j\in[g]\setminus I}\uv_j\Bigr)[\av_I]_t.
\]
In fact, it is an expansion of $\prod_{j=1}^{g}(\uv_j-\av_j)=\prod_{j=1}^{g}\wv_j=\prod_{i=1}^{N}\xv_i$, yielding a correct degree-$t$ sharing of the final product with no additional openings.
Algorithm~\ref{alg:hierarchical_eval} summarizes the complete protocol.


\begin{algorithm}[!htb]
\caption{Single-Round Hierarchical Secure Multiplication}
\label{alg:hierarchical_eval}
\begin{algorithmic}[1]
\STATE \textbf{Input:} Degree-$t$ sharings $([\xv_1]_t,\ldots,[\xv_N]_t)$; group size $K$
\STATE \textbf{Output:} $[\zv]_t$ where $\zv=\prod_{i=1}^{N}\xv_i$
\STATE \textbf{Partition:} $g=\lceil N/K\rceil$ groups $\{\mathrm{Group}_j\}_{j=1}^{g}$

\STATE \textbf{Offline (input-independent; $t<n/2$):}
\STATE \quad\textbf{In-group:} For each $j\in[g]$, sample $([\av_j]_t,[\Av_j]_{K_j t})$ with $\av_j=\Av_j$
\STATE \quad\textbf{Across-group:} Build $[\av_I]_t=\prod_{j\in I}[\av_j]_t$ for all $I\subseteq[g]$ with $|I|\ge 2$ via DN, and set $[\av_\emptyset]_t=[1]_t$, $[\av_{\{j\}}]_t=[\av_j]_t$

\STATE \textbf{Online Layer~1 (one round; groups in parallel):}
\FOR{$j=1$ to $g$ \textbf{in parallel}}
    \STATE $[\wv_j]_{K_j t}\gets \prod_{i\in\mathrm{Group}_j}[\xv_i]_t$
    \STATE $\uv_j\gets \textsc{Open}([\wv_j]_{K_j t}+[\Av_j]_{K_j t})$ \hfill\Comment{robust Reed--Solomon decoding, exact if $2e+s\le n-K_jt-1$, Sec.~\ref{sec:dropout_resilience}}
\ENDFOR

\STATE \textbf{Online Layer~2 (no extra openings):}
\STATE $[\zv]_t\gets [0]_t$ \hfill\Comment{initialize}
\FOR{$I\subseteq[g]$}
    \STATE $\alpha_I\gets (-1)^{|I|}\prod_{j\in[g]\setminus I}\uv_j$ \hfill\Comment{public coefficient}
    \STATE $[\zv]_t\gets [\zv]_t+\alpha_I\cdot[\av_I]_t$
\ENDFOR
\STATE \textbf{Return:} $[\zv]_t$
\end{algorithmic}
\end{algorithm}


\subsubsection{Feasibility and Parameter Selection}
\label{sec:hierarchical_feasibility}

\emph{Feasibility:} $t<n/2$ for DN preprocessing; $t<n/K$ for in-group openings.
\emph{Security:} Each opening $\uv_j=\wv_j+\av_j$ is one-time padded by an independent mask $\av_j$. The across-group BTE combine is a linear combination of hidden sharings $\{[\av_I]_t\}$ with public coefficients, revealing no information beyond the final product.
\emph{Complexity:} Single-round online latency; $O(2^g)$ offline DN multiplications and storage.

\paragraph*{Design guideline (choosing $K$).} The group size $K$ controls the trade-off between storage and privacy threshold:
\[
g = \lceil N/K \rceil, \,
\text{Storage} = O(2^g), \,
\text{Threshold:}\ t < n/K.
\]
Larger $K$ reduces $g$ and thus storage reduces exponentially, but tightens the corruption threshold. Smaller $K$ relaxes the threshold but increases storage. In the extreme cases, $K=N$ gives $g=1$, reducing to a single DN multiplication with trivial aggregation (Appendix~\ref{appendix:single_layer_threshold_adaptive_mul}), while $K=1$ gives $g=N$, reducing to the standard $N$-input BTE~\citep{Ohata2020} with $O(2^N)$ storage. Thus, the proposed framework \emph{unifies} DN multiplication and $N$-BTE as special cases, with $K$ providing a continuous interpolation whose storage $O(2^{\lceil N/K \rceil})$ is exponential in $g=\lceil N/K\rceil$ rather than in $N$, a regime that neither extreme offers.


\subsection{FL Framework via Secure Multiplication}
\label{Secure_FL_Framework}

In this section, we introduce a novel FL framework that leverages the proposed secure multiplications in Section~\ref{sec:hierarchical_nary} for secure aggregations, ensuring user privacy and aggregation correctness. 
To clarify the internal mechanism of the proposed framework, we first describe the update procedures performed by the users and the central server.

\subsubsection{[User Update Procedure]}

\textbf{Step 1 (Sign Gradient Calculation):}  
Each user~$i$ computes the local gradient $\gv_i(\tau)$ using the global model $\thetav(\tau)$ and performs 1-bit quantization to obtain the sign gradient:
\begin{equation}
\xv_i(\tau) = \text{sign}(\gv_i(\tau)), \quad \xv_i(\tau) \in \{-1,1\}^d,
\end{equation}
where $d$ denotes the dimensionality of the global model.

\textbf{Step 2 (Secure Evaluation of $F(\xv(\tau))$):}  
Each user~$i$ securely evaluates its share of the MV polynomial \( F(\xv(\tau)) \), 
where $\xv(\tau) = \sum_{i=1}^n \xv_i(\tau)$, resulting in a $t$-sharing $[F(\xv(\tau))]_t^i$. 
It allows computation of the global sign aggregation without revealing any individual input $\xv_i(\tau)$.  
Further details are provided in Section~\ref{sec:hierarchical_nary} and Algorithm~ \ref{alg:hierarchical_eval}. 
Finally, each user transmits its secret share $[F(\xv(\tau))]_t^i$ to the server.

\subsubsection{[Model Aggregation Procedure]}

Using the received secret shares $\{[F(\xv(\tau))]_t^i : i \in [n]\}$, 
the server reconstructs the aggregated result \( \tilde{\gv}(\tau) \) via MDS-code-based decoding and then broadcasts it to all users:
\begin{align}
\textbf{Decoding:}\, 
F(\xv(\tau)) &= \text{Dec}\!\left(\{[F(\xv(\tau))]_t^i : i \in [n]\}\right),
\label{eq_agg}\\
\textbf{Broadcasting:}\, 
\tilde{\gv}(\tau) &=F(\xv(\tau))= \text{sign}(\xv(\tau)).
\end{align}
The complete round-by-round aggregation procedure, including local gradient computation, share generation, server-side decoding, and model update, is detailed in Algorithm~\ref{alg_SA}.
At each round, every user generates a secret share of the MV polynomial
$F(\xv)$ via the hierarchical secure multiplication
(Algorithm~\ref{alg:hierarchical_eval}), and the server reconstructs
the MV output through MDS-code-based decoding (Eq.~\ref{eq_agg}).
Figure~\ref{fig:flow} in Appendix~\ref{appendix:security_prelim} shows
the message flow of one round and how
Algorithm~\ref{alg:hierarchical_eval} is invoked inside it:
Algorithm~\ref{alg:hierarchical_eval} runs once per monomial of $F$ on
copies of $[\xv]_t$, all invocations in parallel, so the online phase is
one round regardless of the number of monomials.

\begin{algorithm}[!htb]
\caption{Secure MV Aggregation via Proposed Secure Multiplication}
\label{alg_SA}
\begin{algorithmic}[1]
\STATE \textbf{Input:} Initial model $\thetav_0$, learning rate $\eta$, number of users $n$, MV polynomial $F(\xv)$
\FOR{$\tau = 0$ to $T-1$}
    \STATE \textbf{On User $i$:}
    \STATE \hspace{0.1em} Compute local gradient $\gv_i(\tau)$
    \STATE \hspace{0.1em} Quantize: $\xv_i(\tau) = \mathrm{sign}(\gv_i(\tau)) \in \{-1,1\}^d$
    \STATE \hspace{0.1em} Generate share $[F(\xv(\tau))]_t^i$ for $\xv(\tau)=\sum_{i=1}^n \xv_i(\tau)$ using Algorithm~\ref{alg:hierarchical_eval}
    \STATE \hspace{0.1em} Transmit $[F(\xv(\tau))]_t^i$ to the server
    \STATE \textbf{On Server:}
    \STATE \hspace{0.1em} Decode: $F(\xv(\tau)) = \mathrm{Dec}(\{[F(\xv(\tau))]_t^i : i \in [n]\})$
    \STATE \hspace{0.1em} Obtain MV: $\tilde{\gv}(\tau) = F(\xv(\tau)) = \mathrm{sign}(\xv(\tau))$
    \STATE \hspace{0.1em} Broadcast $\tilde{\gv}(\tau)$ to all users
    \STATE \textbf{On User $i$:} $\thetav(\tau{+}1) \gets \thetav(\tau) - \eta\,\tilde{\gv}(\tau)$
\ENDFOR
\STATE \textbf{Output:} Final model $\thetav(T)$
\end{algorithmic}
\end{algorithm}


\section{Theoretical Analysis}

\subsection{Dropout Resilience and Error-Correction Capability}
\label{sec:dropout_resilience}

We consider a system with $n$ parties, a privacy threshold $t$, up to $e$ share corruptions (errors), and up to $s$ stragglers or dropouts (erasures). Throughout, dropouts refer to parties that complete the input-sharing phase
but fail to submit their evaluation shares. Parties that drop before sharing
simply reduce the active set for the current round and are excluded from $n$
before the MV polynomial is instantiated. In the proposed hierarchical secure multiplication, each in-group DN multiplication produces a degree-$K_j t$ sharing, where $K_j \leq K$ is the size of group $j$. The across-group BTE aggregation operates entirely on degree-$t$ sharings without any openings, so the bottleneck for robust decoding lies in the Layer~1 openings.

Throughout, $\textsc{Open}$ in Algorithm~\ref{alg:hierarchical_eval} denotes robust Reed--Solomon decoding of the uploaded shares at the server. It is applied to each Layer~1 opening before the opened value is broadcast, and to the final degree-$t$ reconstruction of Eq.~(\ref{eq_agg}). For a degree-$K_jt$ sharing the underlying code has minimum distance $d_{\min}=n-K_jt$, and with $K$ the maximum group size the binding case is $d_{\min}=n-Kt$. The decoder is the Berlekamp--Welch error-and-erasure decoder, implemented and measured in Appendix~\ref{appendix:microbench}.

A one-shot robust opening always succeeds whenever
$2e + s \le d_{\min} - 1$,
where errors are weighted twice because each error introduces two unknowns (location and value), while each erasure introduces only one unknown (value at a known location).
Thus the maximum correctable errors and erasures are
$e_{\max} = \left\lfloor (d_{\min}-1)/2 \right\rfloor \text{ and } s_{\max} = d_{\min}-1$.

In FL, corrupted-share fractions are typically small while dropouts are frequent. Choosing deliberately smaller thresholds $t \ll n/K$ enlarges $d_{\min}$, thereby improving dropout resilience and reducing expected decoding latency. Reducing $t$ by $\Delta$ increases $d_{\min}$ by $K\Delta$, directly enlarging the feasible $(e,s)$ region.
This configuration yields three key implications:  
(i) enhanced resilience against mixed corruption and dropout behaviors,  
(ii) deterministic one-round decoding within the designed $(e,s)$ envelope, and  
(iii) amortized communication approaching single-opening cost $O(n)$ due to reduced re-opening probability.
A complete derivation of the design rule for deterministic robustness, along with numerical examples and trade-off tables for selected $(t,K)$, is provided in Appendix~\ref{appendix:resilience_details}.


\subsection{Transparency to the Learning Dynamics} 
\label{sec:Convergence}

Within the decoding threshold, secure aggregation does not change the update that the learner would have applied without faults, where $e$ and $s$ are as defined in Section~\ref{sec:threat_model}.

\begin{corollary}[Transparency]
\label{thm:dnrs_convergence}
Suppose each round contains at most $e$ corrupted shares and $s$ dropouts with $2e+s\le d_{\min}-1$. Then the broadcast update $\tilde{\gv}(\tau)$ of Algorithm~\ref{alg_SA} equals the fault-free \textsc{signSGD-MV} update $\mathrm{sign}(\sum_{i=1}^{n}\xv_i(\tau))$ in every round. Consequently every convergence guarantee of \textsc{signSGD-MV} holds unchanged, for instance Theorem~2 of \citet{bernstein2018signsgd} under its Assumptions~1 to 4.
\end{corollary}

\begin{proof}
An MDS code with minimum distance $d_{\min}$ corrects any combination of $e$ errors and $s$ erasures with $2e+s\le d_{\min}-1$. Every Layer~1 opening and the final reconstruction are such decodings (Section~\ref{sec:dropout_resilience}), so each decoded coordinate equals its fault-free value, and the broadcast update is identical to the benign one. The learner therefore follows the fault-free \textsc{signSGD-MV} trajectory, and its guarantees apply as stated.
\end{proof}

\subsection{End-to-End Security}
\label{sec:simulation_security}

We prove the end-to-end information-theoretic security of the proposed secure $N$-input multiplication framework under the standard real/ideal simulation paradigm.

\begin{theorem}[End-to-End Information-Theoretic Security]
\label{thm:end_to_end_poly_main}
Under the feasibility condition $t < \min(\tfrac{n}{2}, \tfrac{n}{K})$, the hierarchical $N$-input multiplication framework achieves information-theoretic security against $t$-bounded semi-honest adversaries. Specifically, for the majority-vote polynomial $F(\xv)$ evaluated with multiplicative depth~$1$, where each multiplication is computed by a single invocation of the hierarchical secure multiplication, the adversary's view is statistically indistinguishable from a simulation depending only on the colluding parties' inputs and the final output $F(\xv)$.
\end{theorem}

The complete proof is provided in Appendix~\ref{appendix:security_proofs}.


\section{Experiments}

\subsection{Experimental Setup}
\label{sec:exp_setup}

\textbf{Datasets and Models.}
We evaluate our framework on three benchmark datasets: MNIST~\citep{LeCun1998gradient}, FMNIST~\citep{Xiao2017fashion}, and CIFAR-10~\citep{Krizhevsky2009learning}. MNIST and FMNIST each contain 60,000 training and 10,000 test samples, while CIFAR-10 comprises 50,000 training and 10,000 test samples.

\textbf{FL Configuration.}
We consider $N_t\!=\!100$ users with non-IID data distributions, where each user is randomly assigned data from two classes following~\citep{Mcmahan2017}. At each global round, a fraction $C \in [0.14, 0.27]$ of users is randomly selected to participate. The prime $p$ is chosen as the smallest prime greater than active user $n$, which determines the exponent count $N \!=\! p - 1$ for the secure multiplication protocol. Detailed hyperparameters are provided in Appendix~\ref{appendix:details_set-up}.

\textbf{Evaluation Protocol.}
Since existing secure aggregation frameworks for sign-based FL do not support dropout recovery and corruption correction within a unified framework, we compare against Hi-SAFE~\citep{Hyeong-Gun}, the closest specialized baseline, referred to as ``Conventional'' hereafter. Note that Hi-SAFE securely computes exactly the same majority vote as \textsc{signSGD-MV}~\citep{bernstein2018signsgd}, so its accuracy is identical to that of \textsc{signSGD-MV}, with the key difference lying in
privacy guarantees. We evaluate under three scenarios: (i) user dropout only, (ii) corrupted submissions only, and (iii) combined dropout and corruption conditions. 
In every scenario, $e$ misbehaving users corrupt whatever they transmit, matching the corruption budget of Section~\ref{sec:threat_model}. A corrupted share in Hi-SAFE renders the reconstructed coordinate an arbitrary element of $\mathbb{F}_p$, but our experiments replace this effect with the strictly weaker one of a single flipped vote per misbehaving user, in favor of the baseline.
Since Hi-SAFE has no correction mechanism, the gains in Tables~\ref{tab:main_results_combined} to \ref{tab:adv_rate} measure the value of in-threshold decoding against an uncorrected baseline rather than against another robust protocol. Decoder behavior beyond the decoding boundary is reported in Table~\ref{tab:microbench_es} of Appendix~\ref{appendix:microbench}.

\subsection{Main Results: Robust and Exact Aggregation Under Combined Threats}
\label{sec:main_results}

Real-world FL environments often exhibit simultaneous user dropouts and corrupted submissions. Table~\ref{tab:main_results_combined} reports test accuracy under these combined conditions across all three datasets.
The proposed framework consistently outperforms the conventional methods across all datasets and threat configurations. On FMNIST, our method achieves up to \textbf{23.43} percentage point higher accuracy under combined 14.3\% dropout and 16.7\% corruption rates. This gain comes from the MDS-code-based decoding mechanism, which enables exact recovery of the target MV result through erasure recovery and error correction within the decoding threshold while preserving end-to-end information-theoretic privacy. Unlike naive approaches that improve robustness by increasing the number of participating clients, the proposed method introduces coding redundancy at the aggregation level and thus achieves robustness without additional participation overhead. Additional results are provided in Appendix~\ref{appendix:additional_experiment_results}.
\begin{table}[t]  
\centering
\caption{Test accuracy (\%) under combined dropout ($s$) and corruption ($e$) conditions. Protocol parameters $(t,K,d_{\min})$: FMNIST $(2,3,8)$, MNIST $(2,7,13)$, CIFAR-10 $(2,4,9)$. Every reported $(s,e)$ satisfies $2e+s\le d_{\min}-1$.}
\label{tab:main_results_combined}
\setlength{\tabcolsep}{1.0pt}
\small
\begin{tabular}{|c|c|c|c|c|}
\hline
\textbf{Dataset} & \textbf{Method} & \textbf{Condition 1} & \textbf{Condition 2} & \textbf{Condition 3} \\
\hline
 & $(s,e)\%$ & $(14.3,0)$ & $(14.3,8.3)$ & $(14.3,16.7)$ \\
\cline{2-5}
FMNIST & Conventional & 71.03 & 64.88 & 54.39 \\
& \textbf{Proposed} & \textbf{77.82} & \textbf{77.82} & \textbf{77.82} \\
\hline
 & $(s,e)\%$ & $(11.1,0)$ & $(11.1,14.3)$ & $(11.1,19.1)$ \\
\cline{2-5}
MNIST & Conventional & 89.91 & 83.60 & 81.93 \\
& \textbf{Proposed} & \textbf{90.49} & \textbf{90.49} & \textbf{90.49} \\
\hline
 & $(s,e)\%$ & $(17.6,0)$ & $(17.6,7.1)$ & $(17.6,14.3)$ \\
\cline{2-5}
CIFAR-10 & Conventional & 27.03 & 25.05 & 23.15\\
& \textbf{Proposed} & \textbf{29.03} & \textbf{29.03} & \textbf{29.03} \\
\hline
\end{tabular}
\end{table}

\subsection{Analysis of Individual Robustness Properties}
\label{sec:individual_analysis}

To better understand the contribution of each robustness mechanism, we analyze dropout resilience and corruption resilience separately.

\subsubsection{Dropout Resilience}
\label{sec:dropout}

\begin{figure}[!htb] 
\centering
\includegraphics[width=0.46\textwidth]{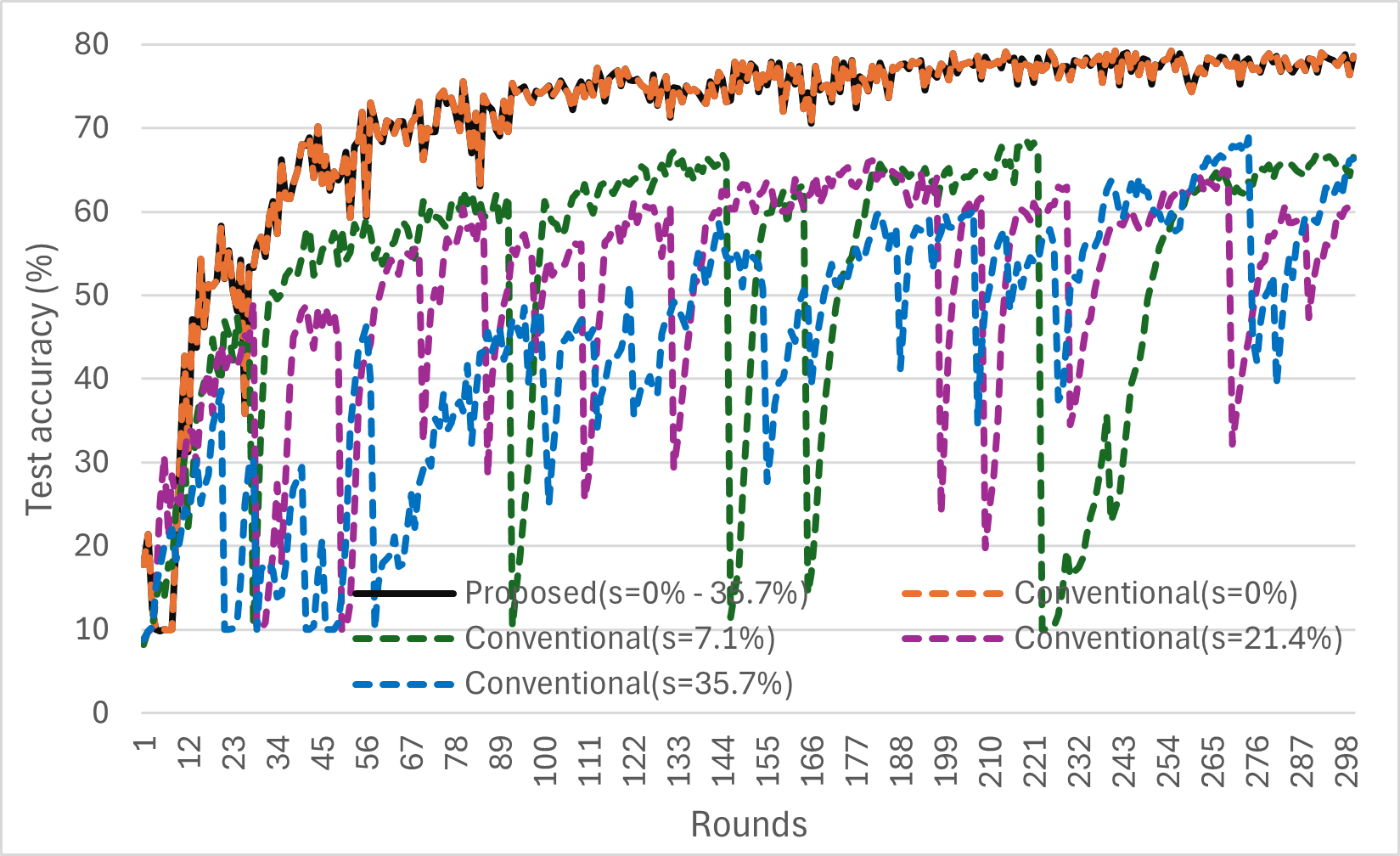}
\caption{Test accuracy under different dropout rates on FMNIST ($C{=}0.14$). The proposed method exhibits complete dropout resilience via MDS-code-based erasure decoding.}
\label{fig:FMNIST_nonIID_n=14}
\end{figure}

Figure~\ref{fig:FMNIST_nonIID_n=14} illustrates model accuracy under varying dropout rates on the FMNIST. The proposed method maintains identical accuracy to the non-dropout baseline ($s{=}0\%$) over all dropout rates within the decoding threshold, demonstrating complete dropout recovery. In contrast, the conventional methods degrade significantly as they lack any mechanism to handle missing contributions.

\begin{table}[!htb]
\centering
\caption{Test accuracy (\%) under varying dropout rates on FMNIST ($C{=}0.14$, $n{=}14$, $(t,K,d_{\min}){=}(2,3,8)$, so up to $s{=}7$ dropouts are correctable).}
\label{tab:dropout_rate}
\setlength{\tabcolsep}{4pt}
\small
\begin{tabular}{|c|cccc|}
\hline
\textbf{Dropout rate} & $s{=}0\%$ & $s{=}7.1\%$ & $s{=}21.4\%$ & $s{=}35.7\%$ \\ 
\hline
Conventional & 77.82 & 65.59 & 57.33 & 57.17 \\ 
\textbf{Proposed} & \textbf{77.82} & \textbf{77.82} & \textbf{77.82} & \textbf{77.82} \\ 
\hline
Improvement & -- & +12.23 & +20.49 & +20.65 \\ 
\hline
\end{tabular}
\end{table}
As shown in Table~\ref{tab:dropout_rate}, the conventional methods suffer a 20.65 percentage-point accuracy drop at 35.7\% dropout, whereas our framework maintains consistent performance through MDS-code-based reconstruction. These results confirm that the proposed method achieves \emph{full recovery} of dropped user contributions within the decoding threshold.

\subsubsection{Corruption Resilience}
\label{sec:adversary}

\begin{figure}[!htb]
\centering
\includegraphics[width=0.45\textwidth]{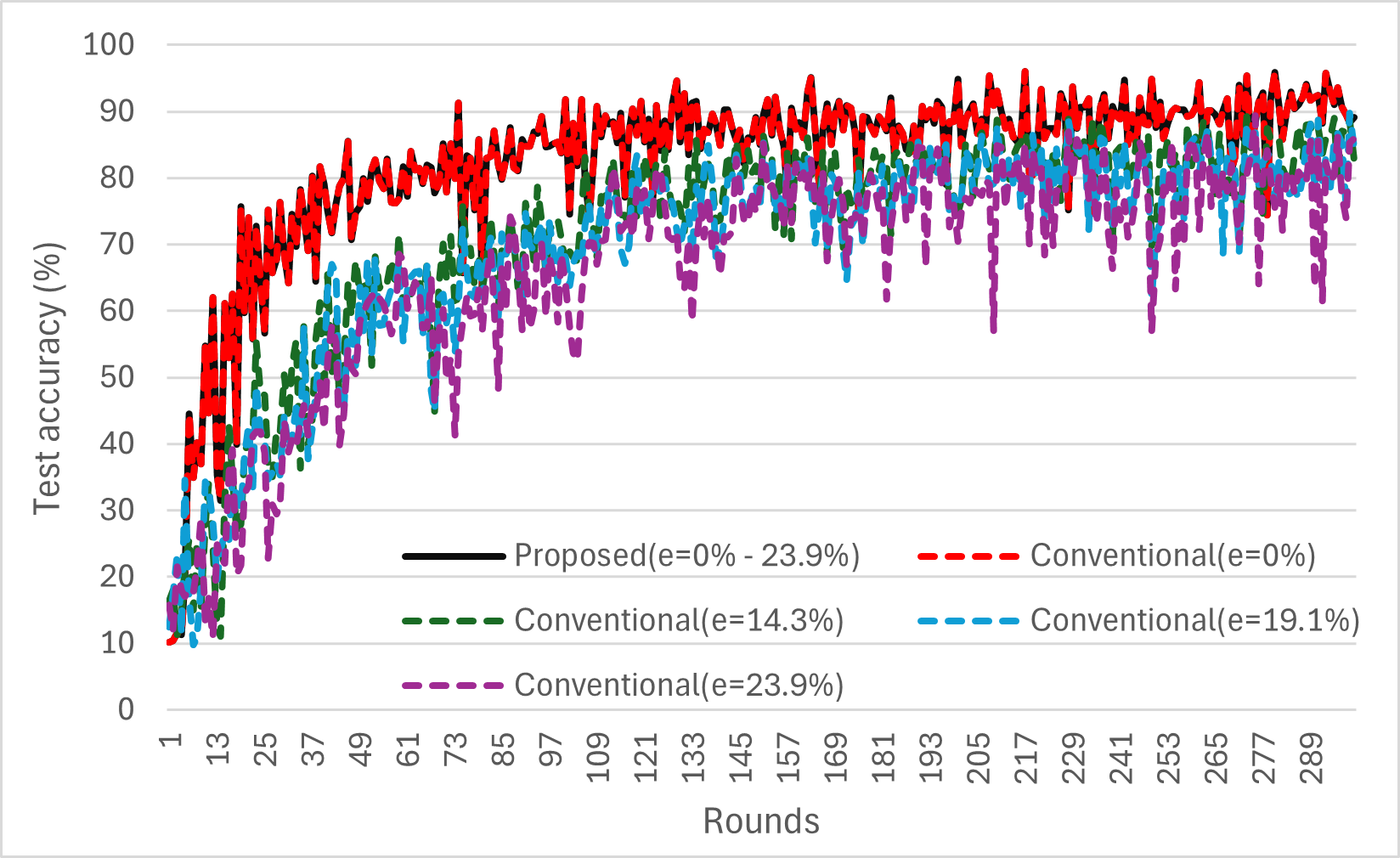}
\caption{Test accuracy under different corruption rates on MNIST ($C{=}0.21$). The proposed method maintains baseline accuracy through MDS-code-based error correction.}
\label{fig:MNIST_nonIID_n=21_ad}
\end{figure}

Figure~\ref{fig:MNIST_nonIID_n=21_ad} shows robustness to adversaries that submit corrupted shares on MNIST. Within the decoding threshold, the proposed method perfectly corrects corrupted shares via MDS-code-based decoding.

\begin{table}[!htb]
\centering
\caption{Test accuracy (\%) under varying corruption rates on MNIST ($C{=}0.21$, $n{=}21$, $(t,K,d_{\min}){=}(2,5,11)$).}
\label{tab:adv_rate}
\setlength{\tabcolsep}{3.5pt}
\small
\begin{tabular}{|c|cccc|}
\hline
\textbf{Corruption rate} & $e{=}0\%$ & $e{=}14.3\%$ & $e{=}19.1\%$ & $e{=}23.9\%$ \\ 
\hline
Conventional & 90.02 & 83.60 & 81.93 & 79.28 \\ 
\textbf{Proposed} & \textbf{90.02} & \textbf{90.02} & \textbf{90.02} & \textbf{90.02} \\ 
\hline
Improvement & -- & +6.42 & +8.09 & +10.74 \\ 
\hline
\end{tabular}
\end{table}

Table~\ref{tab:adv_rate} confirms that our framework preserves full accuracy (90.02\%) even at 23.9\% corruption rate, demonstrating \emph{complete correction of corrupted shares} within the threshold. This validates that the proposed framework combines information-theoretic privacy
with explicit robustness to corruptions within the decoding threshold,
whereas Hi-SAFE does not include such a correction mechanism.  


\subsection{Communication and Computational Efficiency} 
\label{sec:efficiency}
Beyond robustness, practical deployment requires efficient communication and computation. Table~\ref{tab:peruser_comm_latency_N40} compares the per-user costs of Hi-SAFE~\citep{Hyeong-Gun} (Beaver-triple-based protocol) and our hierarchical single-round framework. For $C\!=\!0.40$, we select the smallest prime $p\!=\!41$, yielding $N \!=\! 40$ exponents. We use $C\!=\!0.40$ for the cost analysis so that the group sizes $K\in\{4,5,8,10,20\}$ divide $N\!=\!40$ evenly and the trade-off is visible across the full range of $K$. The accuracy experiments use $C\in[0.14,0.27]$, and their per-coordinate costs follow from the same accounting in Appendix~\ref{appendix:fullmodel} with the corresponding $n$. All metrics assume one field element requires $\lceil\log_2 p\rceil \!=\! 6$ bits, and each opening incurs 12 bits of bidirectional communication.
\begin{table}[t]
\centering
\caption{Per-user, per-coordinate, per-round online/offline cost
comparison ($C{=}0.40$). Percentages indicate the change relative to
Hi-SAFE. The online depth of the proposed method is a single round for
every $K$, an 83.3\% reduction from the six rounds of Hi-SAFE.}
\label{tab:peruser_comm_latency_N40}
\setlength{\tabcolsep}{1.0pt}
\small
\begin{tabular}{lcccc}
\toprule
Method & \makecell{Online Comm.\\(bits)} & \makecell{Depth\\(\#rounds)} & \makecell{Offline Comp.\\(\#mults)} & \makecell{Storage\\(bits)} \\
\midrule
Hi-SAFE & 936 & 6 & 39 & 702 \\
\midrule
\multicolumn{5}{l}{Proposed (varying group size $K$)} \\
$K{=}4$  & 120 ($\downarrow$87.2\%) & 1 & 1013 ($\uparrow$2497\%) & 6198 ($\uparrow$783\%) \\
$K{=}5$  & 96 ($\downarrow$89.7\%)  & 1 & 247 ($\uparrow$533\%)   & 1578 ($\uparrow$125\%) \\
$K{=}8$  & 60 ($\downarrow$93.6\%)  & 1 & 26 ($\downarrow$33.3\%) & 216 ($\downarrow$69.2\%) \\
$K{=}10$ & 48 ($\downarrow$94.9\%)  & 1 & 11 ($\downarrow$71.8\%) & 114 ($\downarrow$83.8\%) \\
$K{=}20$ & 24 ($\downarrow$97.4\%)  & 1 & 1 ($\downarrow$97.4\%)  & 30 ($\downarrow$95.7\%) \\
\bottomrule
\end{tabular}
\end{table}
All costs are reported per invocation of one $N$-input multiplication. 
Detailed cost derivations, an extension to the full MV polynomial at the model dimensions used in our experiments, and microbenchmarks are provided in Appendix~\ref{appendix:cost_analysis}.
Hi-SAFE performs $N{-}1 = 39$ multiplications via a binary tree of depth $\lceil\log_2 N\rceil = 6$. Each Beaver multiplication requires two openings, yielding $2(N{-}1) = 78$ total openings and $78 \times 12 = 936$ bits of per-user communication.

In contrast, the proposed method completes all secure multiplications in a
single round by partitioning the $N=40$ inputs into $g = \lceil N/K \rceil$ groups. Layer~1 performs $g$ parallel DN multiplications (one opening per group), while Layer~2 aggregates group outputs via $g$-input BTE without additional openings. This yields only $g$ openings and $12g$ bits of communication.

At model scale the same accounting gives the per-user, per-round totals of Table~\ref{tab:compact}, including input sharing and final reconstruction. Appendix~\ref{appendix:fullmodel} derives every entry.
\begin{table}[t]
\centering
\caption{Per-user, per-round cost for the full MV polynomial on FMNIST ($d{=}28.9$K, $n{=}40$), inclusive of input sharing and final reconstruction.}
\label{tab:compact}
\setlength{\tabcolsep}{3pt}
\small
\begin{tabular}{lccc}
\toprule
Method & \makecell{Online\\Comm.} & \makecell{Online\\Depth} & \makecell{Preprocessing\\Material} \\
\midrule
Hi-SAFE          & 36.3 MB & 6 & 25.9 MB \\
Proposed, $K{=}8$  & 4.4 MB  & 1 & 6.8 MB \\
Proposed, $K{=}20$ & 3.0 MB  & 1 & 1.5 MB \\
\bottomrule
\end{tabular}
\end{table}
The group size $K$ controls the trade-off. Larger $K$ reduces the number
of groups $g$ and hence the online communication ($12g$ bits),
across-group storage, and offline computation (both $O(2^g)$), but
tightens the threshold constraint $t < n/K$. As shown in
Table~\ref{tab:peruser_comm_latency_N40}, small $K$ (e.g., $K{=}5$)
incurs high offline cost due to the exponential dependence on $g$,
whereas moderate-to-large $K$ yields gains across all metrics, up to
97.4\% lower online communication, a six-to-one reduction in online
interaction depth, up to 97.4\% lower offline computation, and up to
95.7\% lower storage than Hi-SAFE, with
information-theoretic privacy against semi-honest adversaries. The
largest saving at $K{=}20$ corresponds to the minimum threshold
$t{=}1$, whereas a stronger threshold $t{=}9$ limits $K \le 4$ and
still yields an 87.2\% reduction (Appendix~\ref{app:threshold-tradeoff}).

\section{Conclusion}
\label{sec:conclusion}

We present an end-to-end secure aggregation framework for sign-based FL, which directly evaluates MV polynomials. At its core, we introduce a new \emph{hierarchical secure multiplication architecture} based on $K$-parameterized grouped multiplication, enabling single-round online execution with an explicit trade-off between offline storage and robustness.
Under the honest-majority assumption, the framework provides information-theoretic privacy against $t$-bounded semi-honest adversaries. In addition, MDS-code-based decoding enables exact recovery from dropouts and corrupted shares within the designed decoding region. Overall, we show that secure aggregation for sign-based FL can be made low-latency and robustness-aware while revealing only the final MV output and hiding all intermediate values.
The semi-honest honest-majority assumption is an additional non-collusion assumption and is not implied by the majority rule of the learning algorithm. We adopt it because information-theoretic security of general functions is classically impossible without an honest majority, and because it is the setting in which single-round robust openings are available. Our privacy guarantee is per round. With participant subsets that change across rounds, per-round secure aggregation does not by itself imply privacy over the training trajectory. Extending the analysis to multiple rounds, for instance by batching participants into fixed groups across rounds, is left to future work.
Faults in the input-sharing phase, such as a user distributing inconsistent shares, are outside the corruption guarantee of the proposed framework. Extending the protocol to the malicious setting through verifiable secret sharing or MAC-based consistency checks remains an important direction for future work.

\section*{Acknowledgments}
This work was supported by the Korea government (MSIT) through the National Research Foundation of Korea (NRF) grant (No. RS-2024-00409492) and the Institute of Information \& Communications Technology Planning \& Evaluation (IITP) grant under the artificial intelligence semiconductor support program to nurture the best talents (No. IITP-2027-RS-2023-00253914).

\bibliography{aaai2027}


\appendix


\twocolumn[
\begin{center}
    {\LARGE\bfseries End-to-End Secure Aggregation for Lightweight \textsc{signSGD} Federated Learning \\[0.3em]
    (Supplementary Material)}
    \vspace{1.5em}
\end{center}
]

\section{Comparison with Existing Secure Aggregation Methods}
\label{sec:existing_secureAGG}

\begin{table*}[!bt]
    \centering
    \setlength{\tabcolsep}{0.0pt}
    \caption{Comparison of the proposed method with existing privacy-preserving aggregation methods}
    \label{tab:comparison}
    \small
    \begin{tabular}{|c|c|c|c|c|c|c|c|}
        \hline
        \textbf{Method} & 
        \textbf{\shortstack{Security\\Model}} & 
        \textbf{\shortstack{Information Visible\\to Server}} & 
        \textbf{\shortstack{Accuracy\\Loss}} & 
        \textbf{\shortstack{Comm.\\Efficiency}} & 
        \textbf{\shortstack{Comp.\\Cost}} & 
        \textbf{\shortstack{Dropout\\Resilience}}& 
        \textbf{\shortstack{Corruption\\Resilience}}\\
        \hline
        \shortstack{Masking\\\citep{bonawitz2017practical}} & 
        \shortstack{Computational\\(Double Masking)} & 
        Summation Values & 
        No & 
        Low & 
        High & 
        \ding{51}& 
        \ding{51} \\
        \hline
        \shortstack{Local DP\\\citep{lyu2021dp}} &
        \shortstack{Information-Theoretic\\($\varepsilon$-LDP)} &
        \shortstack{Noisy\\Sign Gradients} & 
        High & 
        High & 
        Low & 
        \ding{51}& 
        \ding{55}\\
        \hline
        \shortstack{HE\\\citep{Cheon2017}} & 
        \shortstack{Computational\\(RLWE-based HE)} & 
        \shortstack{No\\(Fully Encrypted)}&  
        No & 
        \shortstack{Very\\Low} & 
        \shortstack{Very\\High} & 
        \ding{55}& 
        \ding{55}\\
        \hline
        \shortstack{\textsc{signSGD-MV}\\\citep{bernstein2018signsgd}} & 
        None & 
        Raw Sign Gradients & 
        No & 
        \shortstack{Very\\High} & 
        \shortstack{Very\\Low} & 
        \ding{55}& 
        \ding{55}\\
        \hline
        \shortstack{S$^3$GD-MV\\\citep{Park2023ISIT}} & 
        None & 
        \shortstack{Raw Sparse\\Sign Gradients} & 
        No & 
        \shortstack{Very\\High} & 
        \shortstack{Very\\Low} & 
        \ding{55}& 
        \ding{55}\\
        \hline
        \shortstack{Sign-based GD\\\citep{jin2024sign}} & 
        None & 
        Raw Sign Gradients & 
        No & 
        \shortstack{Very\\High} & 
        \shortstack{Very\\Low} & 
        \ding{55}& 
        \shortstack{\ding{51}\\(Byzantine rule)}\\
        \hline
        \shortstack{Election Coding\\\citep{sohn2020election}} & 
        None & 
        Coded Sign Votes & 
        No & 
        High & 
        Low & 
        \ding{55}& 
        \shortstack{\ding{51}\\(Byzantine)}\\
        \hline
        \shortstack{DReS-FL\\\citep{shao2022dres}} & 
        \shortstack{Information-Theoretic\\(Lagrange coded)} & 
        Coded Secret Shares & 
        No & 
        Medium & 
        High & 
        \ding{51}& 
            \ding{55} \\
        \hline
        \shortstack{Hi-SAFE\\\citep{Hyeong-Gun}} & 
        \shortstack{Computational\\(Beaver Triples)} & 
        Final MV Only & 
        No & 
        Medium & 
        High & 
        \ding{55}& 
        \ding{55}\\
        \hline
        \textbf{\shortstack{Proposed\\Method}} & 
        \shortstack{\textbf{Information-Theoretic}\\\textbf{(DN with $g$-BTE)}} & 
        \textbf{Final MV Only} & 
        \textbf{No} & 
        \textbf{High} & 
        \textbf{Moderate} & 
        \textbf{\shortstack{\ding{51}\\(\textbf{Recovery})}}& 
        \textbf{\shortstack{\ding{51}\\(\textbf{Correction})}}\\
        \hline
    \end{tabular}
\end{table*}
Table~\ref{tab:comparison} summarizes the positioning of the proposed method
relative to representative privacy-preserving aggregation approaches for FL.
The comparison is intended to highlight broad differences in security model,
server-visible information, communication/computation profile, and robustness
properties, rather than to claim strict dominance on every axis.

Masking-based protocols are effective for linear secure aggregation, but when used
in sign-based settings they do not directly provide the same MV-oriented output
semantics targeted in this work.
Local DP offers formal privacy protection at the cost of injected noise and the
resulting accuracy degradation.
Homomorphic encryption supports strong encrypted computation, but remains expensive
for repeated nonlinear aggregation.
Hi-SAFE is the closest specialized baseline for secure MV aggregation in
\textsc{signSGD}-MV, but it is based on Beaver-triple-based secure multiplication
and does not include the decoding-based recovery/correction mechanism considered
here.

In contrast, the proposed method provides information-theoretic privacy under an
honest-majority assumption against semi-honest adversaries, while additionally
supporting exact recovery from dropouts and correction of corrupted shares
within the designed decoding threshold.
Its main contribution is therefore a \emph{method/architecture} specifically designed for MV-based sign aggregation, rather than a universally dominant secure aggregation primitive.
The architecture is well matched to this setting because it combines low online latency, direct alignment with the target MV semantics, and explicit robustness guarantees within a prescribed decoding region.

\section{Tie-Breaking Policies and Precomputed MV Polynomials}
\label{MV polynomials}

The construction of the MV polynomial \(F(\xv)\) from the finite-field
indicator function is given in Section~\ref{sec:mv_poly},
Eqs.~\eqref{eq:indicator} and \eqref{eq:MV_poly}. This appendix
complements it with the tie-breaking policies that determine
$\mathrm{sign}(0)$ and with precomputed polynomials for representative
values of $n$.

\paragraph{Tie-breaking Policy.}
\label{appendix:Precomputed polynomial}
When $n$ is even, a tie ($x = \sum_{i=1}^{n} g_i^{(j)} = 0$) may occur,
and the tie-breaking policy can be defined as follows:
\begin{itemize}[leftmargin=1.5em]
    \item $\mathrm{sign}(0) \in \{-1, +1\}$: the tie is resolved into a
    binary decision (1-bit output of $F$),
    \item $\mathrm{sign}(0) = 0$: the tie is represented as a distinct
    third state (2-bit output of $F$).
\end{itemize}
This policy impacts both the structure of $F$ and the communication
bandwidth requirements. When $n$ is odd, a tie cannot occur and the two
policies coincide.

\paragraph{Structural effect of the policy.}
The two policies differ exactly in the even part of \(F(\xv)\). Since
$\mathrm{sign}(-m) = -\mathrm{sign}(m)$ for $m \neq 0$, all even-degree
coefficients of the odd part vanish, and the tie term contributes the
even part $-\mathrm{sign}(0)\,(x^{p-1} - 1)$. The binary policy
therefore adds a degree-$(p{-}1)$ term and a constant to an otherwise
odd polynomial, whereas the policy $\mathrm{sign}(0) = 0$ removes both,
as visible in every row of Table~\ref{table:majority_vote}. At the
experimental scale $n{=}40$, $p{=}41$, this is why the binary policy
yields the degree-$40$ monomial counted in the cost analysis of
Appendix~\ref{appendix:cost_analysis}.

\paragraph{Precomputed Table of MV Polynomials.}
Once $n$ and the tie-breaking policy are fixed, \(F(\xv)\) can be
systematically derived from Eq.~\eqref{eq:MV_poly} and precomputed in
the offline phase. Table~\ref{table:majority_vote} lists representative
examples according to each policy, adapted from
Hi-SAFE~\citep{Hyeong-Gun}.

\begin{table}[!tb]
    \centering
    \caption{Precomputed MV polynomials \( F(\xv) \) according to each tie-breaking policy}
    \label{table:majority_vote}
    \setlength{\tabcolsep}{1.0pt}
    \small
    \begin{tabular}{|c|c|c|}
    \hline
    \#Users & \( \text{sign}(0)\in \{-1, +1\} \) & \( \text{sign}(0) = 0 \) \\ \hline 
    $n=2$ & \( \xv^2 + 2\xv + 2  \) & \(2\xv \pmod{3} \) \\ 
    $n=3$ & \( 2\xv^3 + 4\xv  \) & \( 2\xv^3 + 4\xv \pmod{5} \) \\
    $n=4$ & \( \xv^4 + 3\xv^3 + \xv + 4  \) & \( 3\xv^3 + \xv \pmod{5} \) \\
    $n=5$ & \( 3\xv^5 + 2\xv^3 + 3\xv \) & \( 3\xv^5 + 2\xv^3 + 3\xv \pmod{7} \) \\
    $n=6$ & \( \xv^6 + 4\xv^5 + 5\xv^3 + 4\xv + 6 \) & \( 4\xv^5 + 5\xv^3 + 4\xv \pmod{7} \) \\ \hline
    \end{tabular}
\end{table}


\section{Single-Layer $N$-input Multiplication (Special Case)}
\label{appendix:single_layer_threshold_adaptive_mul}

This appendix describes a single-layer $N$-input multiplication protocol, which arises as a special case of the hierarchical framework in Section~\ref{sec:hierarchical_two_layer} when $K{=}N$ and $g{=}1$, i.e., when all $N$ inputs are combined into a single group with no across-group BTE aggregation.

The protocol extends conventional 2-input DN multiplication to directly perform an $N$-input multiplication within a single layer.
By using a single masked opening while maintaining degree-$t$ sharings, it eliminates additional aggregation layer or intermediate sharings.
The protocol is feasible under the threshold condition $t<n/N$ and achieves information-theoretic security in a single online round.

\paragraph*{Protocol.}
For each $N$-ary operation, prepare a double sharing $([\av]_t,[\Av]_{Nt})$ with $\av=\Av$. Given degree-$t$ inputs $\{[\xv_\ell]_t\}_{\ell=1}^{N}$, compute the local product
\[
[\wv]_{Nt} \leftarrow \prod_{\ell=1}^{N} [\xv_\ell]_t,
\]
perform a masked opening
\[
\uv \leftarrow \textsc{Open}\bigl([\wv]_{Nt} + [\Av]_{Nt}\bigr),
\]
and output the degree-$t$ sharing
\[
[\zv]_t \leftarrow \uv - [\av]_t.
\]
Since $\uv = \wv + \av$, this yields a correct sharing of $\zv = \wv = \prod_{\ell=1}^{N}\xv_\ell$.

\begin{algorithm}[!htb]
\caption{Single-Layer Single-Round $N$-input Multiplication}
\label{alg:single_layer_threshold_adaptive}
\begin{algorithmic}[1]
\STATE \textbf{Input:} Degree-$t$ sharings $([\xv_1]_t,\dots,[\xv_N]_t)$
\STATE \textbf{Parameter:} $N\!\ge\!2$ with $Nt<n$
\STATE \textbf{Output:} Degree-$t$ sharing $[\zv]_t$ of $\zv=\prod_{\ell=1}^{N}\xv_\ell$

\vspace{2pt}
\STATE \textbf{Offline (no openings):}
\STATE \quad Sample $([\av]_t,[\Av]_{Nt})$ with $\av=\Av$

\vspace{2pt}
\STATE \textbf{Online (one opening):}
\STATE \quad $[\wv]_{Nt} \gets \prod_{\ell=1}^{N} [\xv_\ell]_t$ \hfill\Comment{local product, degree $Nt$}
\STATE \quad $\uv \gets \textsc{Open}([\wv]_{Nt} + [\Av]_{Nt})$ \hfill\Comment{$Nt<n$}
\STATE \quad $[\zv]_t \gets \uv - [\av]_t$ \hfill\Comment{degree-$t$ sharing}
\STATE \textbf{Return:} $[\zv]_t$
\end{algorithmic}
\end{algorithm}

\paragraph*{Relation to the hierarchical secure multiplication.}
In the hierarchical framework (Section~\ref{sec:hierarchical_two_layer}), the group size $K$ determines the number of groups $g=\lceil N/K\rceil$. Setting $K{=}N$ yields $g{=}1$, so that all inputs are processed in a single group and the across-group $g$-input BTE becomes trivial (single DN multiplication). In this limit, the hierarchical protocol is reduced exactly to the single-layer variant above, with feasibility condition $t<n/N$ and one masked opening for the entire $N$-input multiplication.

\section{Detailed Dropout-Resilience Analysis}
\label{appendix:resilience_details}

\subsection{General Decoding Condition and Design Rule}

In the hierarchical secure multiplication framework, Layer~1 performs $g$ parallel in-group DN multiplications, each group $j$ producing a degree-$K_j t$ sharing (where $K_j \leq K$). The robust opening of these sharings requires MDS-code-based decoding with minimum distance $d_{\min} = n - Kt$.

For deterministic one-round success, the privacy threshold $t$ must satisfy
\begin{equation}
t \le 
\left\lfloor 
\frac{n - s_{target} - 2e_{target} - 1}{K}
\right\rfloor,
\label{eq:design_rule_appendix}
\end{equation}
while also meeting the privacy requirement $t \ge t_{\min}^{\mathrm{privacy}}$.  

Deployments often set $t$ near classical upper bounds (e.g., $\lfloor (n-1)/2 \rfloor$ or $\lfloor (n-1)/3 \rfloor$), but smaller thresholds (e.g., $n/4$ or $n/5$) are also practically useful and enable significantly larger $d_{\min} = n - Kt$.  
Because dropouts correspond to known-location erasures and corrupted shares correspond to errors, the bound
\[
2e + s \le d_{\min} - 1
\]
precisely characterizes the success condition for each aggregation round for the number of erasures $s$ and the number of errors $e$.

\paragraph*{Relation to hierarchical construction parameters.}
The group size $K$ in the hierarchical secure multiplication serves dual purposes:
\begin{itemize}
    \item \emph{Efficiency:} Larger $K$ reduces the number of groups $g = \lceil N/K \rceil$, thereby decreasing across-group BTE storage ($O(2^g)$ subset sharings plus $2g$ field elements for the per-group double sharings) and communication overhead ($2\lceil\log_2 p\rceil g$ bits).
    \item \emph{Robustness:} Larger $K$ increases the opening degree ($Kt$), reducing $d_{\min} = n - Kt$ and thus the dropout and corruption (erasure and error) tolerance.
\end{itemize}
This creates a trade-off: aggressive choices of $K$ (e.g., $K = N$) minimize storage but tighten both the threshold constraint ($t < n/K$) and the dropout and corruption resilience ($d_{\min} = n - Kt$).

\subsection{Erasure/Error Trade-off for Representative $(t,K)$ Choices}

Table~\ref{tab:resilience_tradeoff} summarizes the feasible (i.e., correctable) regions for $n=100$ and various $(t,K)$ pairs.

\begin{table}[!htb]
\centering
\caption{Erasure/Error tolerance for selected $(t,K)$ at $n=100$ (valid when $t < n/K$).}
\label{tab:resilience_tradeoff}
\setlength{\tabcolsep}{1.0pt}
\small
\begin{tabular}{|c|c|c|c|c|c|}
\hline
$t$ & $K$ & $d_{\min}\!=\!n\!-\!Kt$ & $s_{\max}$ (if $e\!=\!0$) & $e_{\max}$ (if $s\!=\!0$) & Feasible $(e,s)$ \\ \hline
33 & 2 & 34 & 33 & 16 & $2e+s \le 33$ \\
25 & 2 & 50 & 49 & 24 & $2e+s \le 49$ \\ \hline
25 & 3 & 25 & 24 & 12 & $2e+s \le 24$ \\
20 & 3 & 40 & 39 & 19 & $2e+s \le 39$ \\ \hline
20 & 4 & 20 & 19 & 9  & $2e+s \le 19$ \\
15 & 4 & 40 & 39 & 19 & $2e+s \le 39$ \\ \hline
15 & 5 & 25 & 24 & 12 & $2e+s \le 24$ \\
10 & 5 & 50 & 49 & 24 & $2e+s \le 49$ \\ \hline
\end{tabular}
\end{table}

As the table illustrates, decreasing $t$ proportionally increases $d_{\min}$, thereby enlarging the feasible correction region and reducing expected latency. This highlights a clear trade-off between privacy threshold, dropout and corruption resilience, and round complexity.

\section{Information-Theoretic Security of the Hierarchical Secure Multiplication}
\label{appendix:security_proofs}

\subsection{Preliminaries and Model}
\label{appendix:security_prelim}

\paragraph*{Secret-sharing model.}
We adopt Shamir secret sharing over $\mathbb{F}_p$. A degree-$d$ sharing $[\xv]_d$ represents a value $\xv\in\mathbb{F}_p$ via a polynomial $g(X)$ of degree at most $d$ with $g(0)=\xv$. Multiplication of $m$ degree-$t$ sharings yields a degree-$mt$ sharing.

\paragraph*{Feasibility condition.}
Throughout this appendix, we assume the unified feasibility condition
\begin{equation}
\label{eq:feasibility_appendix}
t < \min\!\Big(\tfrac{n}{2},\,\tfrac{n}{K}\Big),
\end{equation}
where $K \ge 2$ is the group size bound. This condition serves two purposes:
\begin{itemize}
    \item \textbf{Correctness of opening:} The condition $t < n/K$ ensures $K_j t < n$ for all groups, so that degree-$K_j t$ sharings can be correctly reconstructed.
    \item \textbf{Privacy of shares:} For any degree-$d$ sharing with $d \ge t$, a coalition holding at most $t$ shares learns no information about the secret.
\end{itemize}
The condition $t < n/2$ additionally guarantees the security of DN-based preprocessing under an honest majority~\citep{damgaard2007scalable}.

\paragraph*{Preprocessing assumption.}
We assume an \emph{ideal preprocessing phase} executed before any inputs are determined, which securely generates:
\begin{itemize}
    \item for each group $j\in[g]$, a \emph{double sharing}
    $([\av_j]_t,[\Av_j]_{K_j t})$ where both sharings encode the \emph{same} secret $\av_j=\Av_j\stackrel{\$}{\leftarrow}\mathbb{F}_p$;
    \item for each subset $I\subseteq[g]$ with $|I|\ge 2$, a degree-$t$ sharing $[\av_I]_t$ of the product $\av_I:=\prod_{j\in I}\av_j$,
    constructed via DN multiplication with degree reduction (cf.\ Eq.~\eqref{eq:subset product}).
\end{itemize}
For notational completeness in Layer~2, we define $[\av_\emptyset]_t := [\mathbf{1}]_t$ (locally computable) and $[\av_{\{j\}}]_t := [\av_j]_t$ for singletons. We model this preprocessing as an ideal functionality that outputs fresh Shamir sharings of the specified secrets, with uniformly random coefficients independent of other protocol values.

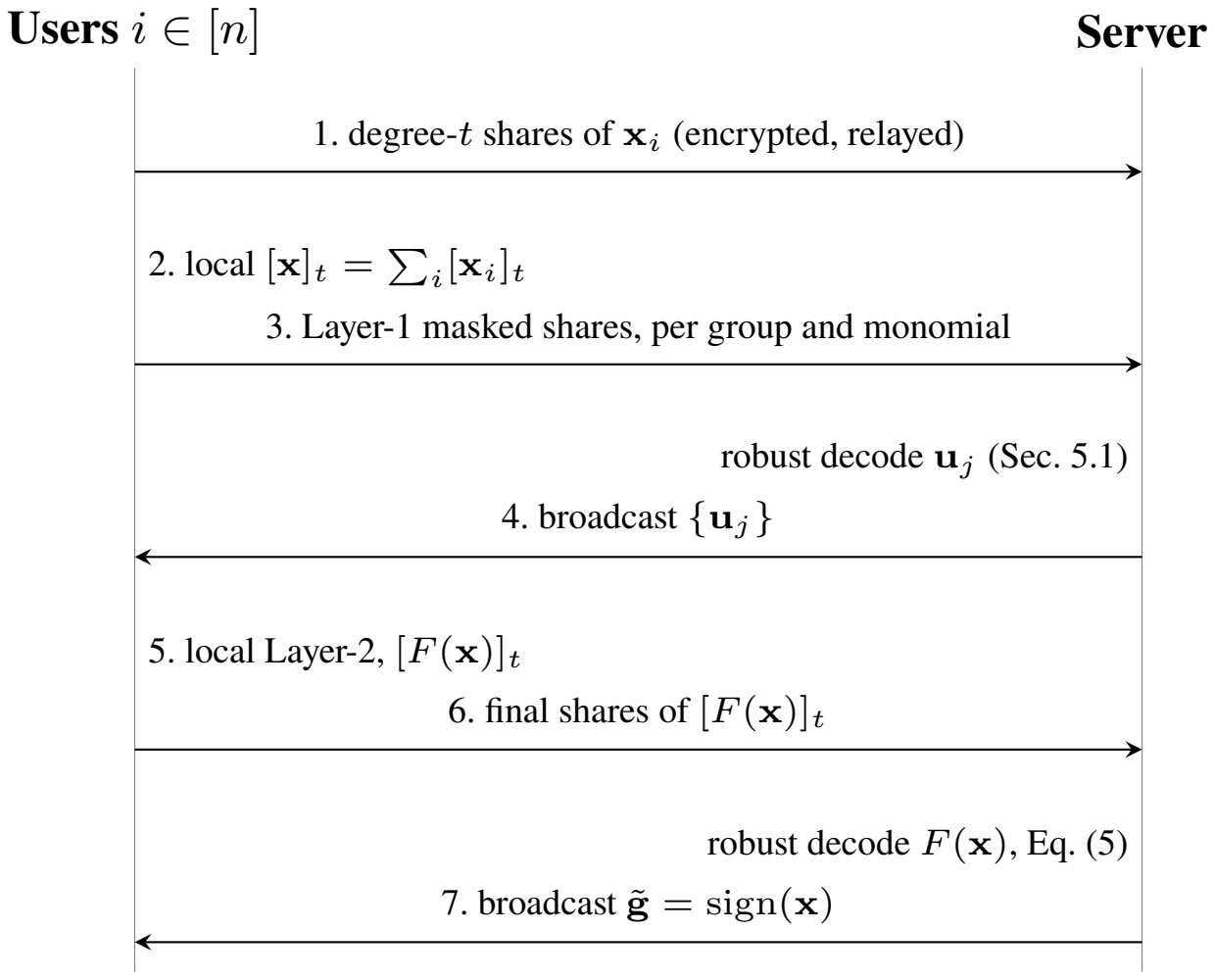
\begin{figure}[t]
\centering
\begin{tikzpicture}[>=stealth, every node/.style={font=\scriptsize}, x=1cm, y=1cm]
\node[font=\small\bfseries] (u) at (0,0.25) {Users $i\in[n]$};
\node[font=\small\bfseries] (s) at (6.8,0.25) {Server};
\draw[very thin,gray] (0,0) -- (0,-6.1);
\draw[very thin,gray] (6.8,0) -- (6.8,-6.1);
\draw[->] (0,-0.7) -- (6.8,-0.7) node[midway,above] {1. degree-$t$ shares of $\xv_i$ (encrypted, relayed)};
\node[anchor=west,fill=white,inner sep=1pt] at (0.05,-1.35) {2. local $[\xv]_t=\sum_i[\xv_i]_t$};
\draw[->] (0,-2.0) -- (6.8,-2.0) node[midway,above] {3. Layer-1 masked shares, per group and monomial};
\node[anchor=east,fill=white,inner sep=1pt] at (6.75,-2.65) {robust decode $\uv_j$ (Sec.~\ref{sec:dropout_resilience})};
\draw[<-] (0,-3.3) -- (6.8,-3.3) node[midway,above] {4. broadcast $\{\uv_j\}$};
\node[anchor=west,fill=white,inner sep=1pt] at (0.05,-3.95) {5. local Layer-2, $[F(\xv)]_t$};
\draw[->] (0,-4.6) -- (6.8,-4.6) node[midway,above] {6. final shares of $[F(\xv)]_t$};
\node[anchor=east,fill=white,inner sep=1pt] at (6.75,-5.25) {robust decode $F(\xv)$, Eq.~(\ref{eq_agg})};
\draw[<-] (0,-5.9) -- (6.8,-5.9) node[midway,above] {7. broadcast $\tilde{\gv}=\mathrm{sign}(\xv)$};
\end{tikzpicture}
\caption{Message flow of one round under the channel assumptions of
Appendix~\ref{appendix:security_prelim}. Steps 3 and 4 form the single
online round of Algorithm~\ref{alg:hierarchical_eval} and are executed
in parallel for all monomials of $F$. Steps 1 and 6 are common to any
secret-sharing based aggregation. Preprocessing
(Algorithm~\ref{alg:hierarchical_eval}, offline) runs before step 1 and
is not shown.}
\label{fig:flow}
\end{figure}

\paragraph*{Channel and composition assumptions.}
All share transfers between users use private channels. In the implementation they are pairwise authenticated encrypted channels with the server acting as a relay, so the server sees only ciphertexts of input shares and of preprocessing shares. The analysis below is information-theoretic in the private-channel model, and the implemented protocol inherits computational security from the encryption. Preprocessing is the ideal functionality above, realized by DN multiplication under $t<n/2$~\citep{damgaard2007scalable}. The semi-honest adversary is a coalition of the server and at most $t$ users. Its view consists of the coalition's inputs, the public parameters and participant set, the uploaded degree-$K_jt$ shares and the opened values $\uv_j$ of every Layer~1 opening, and the $n$ final shares of $[F(\xv)]_t$.
Figure~\ref{fig:flow} depicts the message flow of one round under these
assumptions, including the relayed input sharing, the Layer~1 openings,
and the final reconstruction that together form the adversary's view.

\paragraph*{Security notion.}
Let $\mathcal{A}$ be a semi-honest adversary corrupting a fixed set $\mathcal{C}\subseteq[n]$ with $|\mathcal{C}|\le t$. Let $\mathsf{REAL}_{\mathcal{C}}^{\Pi}(\xv)$ denote the joint view of all parties in $\mathcal{C}$, consisting of their inputs and all opened values during the protocol execution. 
Following standard MPC terminology, corrupted parties in this appendix refers to the semi-honest coalition $\mathcal{C}$ controlled by the privacy adversary, distinct from the share-level corruption budget $e$ of Section~\ref{sec:threat_model}. The two budgets are compatible. The online phase is a single non-reactive round in which every honest message is determined before any corrupted value can influence it, so tampering with one's own shares does not enlarge the tamperer's view. Within the decoding region $2e + s \le d_{\min}-1$, the robust opening recovers the fault-free values, so the simulated transcript of Theorem~\ref{thm:hierarchical_security_appendix} is unchanged. Hence the privacy guarantee holds against any $t$-bounded coalition regardless of tampering, and $e$ may be exhausted outside that coalition, for instance by transmission faults. A party that both tampers and infers counts toward both $t$ and $e$.

\begin{definition}[Information-theoretic security]
\label{def:it_security_appendix}
A protocol $\Pi$ computing a function $F$ is \emph{information-theoretically secure} against $t$-bounded semi-honest adversaries if there exists a simulator $\mathsf{SIM}$ such that for all inputs $\xv=(x_1,\dots,x_n)$,
\[
\mathsf{REAL}_{\mathcal{C}}^{\Pi}(\xv)
\;\stackrel{s}{\equiv}\;
\mathsf{SIM}\!\bigl(\mathcal{C},\{x_i\}_{i\in\mathcal{C}}, F(\xv)\bigr),
\]
where $\stackrel{s}{\equiv}$ denotes statistical indistinguishability.
\end{definition}

\paragraph*{Shamir privacy.}
The following standard fact is used throughout: for any degree-$d$ sharing and any set $\mathcal{C}$ with $|\mathcal{C}|\le d$, the shares $\{[\xv]_d(i)\}_{i\in\mathcal{C}}$ are uniformly distributed over $\mathbb{F}_p^{|\mathcal{C}|}$, independent of the secret $\xv$.

\subsection{Security of Component Protocols}

\begin{lemma}[Security of in-group DN multiplication]
\label{lem:ingroup_security_appendix}
Under the condition~\eqref{eq:feasibility_appendix}, each in-group DN multiplication reveals only the masked value $\uv_j=\wv_j+\av_j$, where $\av_j\stackrel{\$}{\leftarrow}\mathbb{F}_p$ is independent of $\wv_j$. Consequently, $\uv_j$ is uniformly distributed over $\mathbb{F}_p$ and statistically independent of $\wv_j$.
\end{lemma}

\begin{proof}
For group $j$ of size $K_j$ where $2 \le K_j \le K$, the local product $[\wv_j]_{K_j t}\leftarrow\prod_{i\in\mathrm{Group}_j}[\xv_i]_t$ has degree $K_j t$. By~\eqref{eq:feasibility_appendix}, $K_j t < n$, so opening is correct.

Since $\av_j\stackrel{\$}{\leftarrow}\mathbb{F}_p$ and is independent of $\wv_j$, the opened value $\uv_j=\wv_j+\av_j$ satisfies
$\Pr[\uv_j=u]=\Pr[\av_j=u-\wv_j]=1/p$ for all $u\in\mathbb{F}_p$. Thus $\uv_j$ is uniform and independent of $\wv_j$ (one-time pad property).

A simulator can sample $\tilde{u}_j \stackrel{\$}{\leftarrow} \mathbb{F}_p$, producing a value with the same distribution as the real $\uv_j$.
\end{proof}

\begin{lemma}[Security of across-group BTE aggregation]
\label{lem:across_group_security_appendix}
Under~\eqref{eq:feasibility_appendix}, given the public masked values $\{\uv_j\}_{j=1}^{g}$, the across-group $g$-input BTE aggregation reveals no additional information.
\end{lemma}

\begin{proof}
In Layer~2 (Algorithm~\ref{alg:hierarchical_eval}), parties compute
\[
[\zv]_t = \sum_{I\subseteq[g]} \alpha_I \cdot [\av_I]_t,
\]
where $\alpha_I=(-1)^{|I|}\prod_{j\in[g]\setminus I}\uv_j$ are public coefficients.

The sharings used are: $[\av_\emptyset]_t = [\mathbf{1}]_t$ (locally computable), $[\av_{\{j\}}]_t = [\av_j]_t$ (base masks), and $[\av_I]_t$ for $|I|\ge 2$ (from preprocessing). All are available as specified in the preprocessing assumption.

Layer~2 is a \emph{linear combination} of pre-held sharings with no new openings. Since Layer~2 performs no openings, it contributes nothing to the adversary's view.
\end{proof}

\subsection{Main Security Results}

\begin{theorem}[Security of hierarchical $N$-input multiplication]
\label{thm:hierarchical_security_appendix}
Under~\eqref{eq:feasibility_appendix}, the hierarchical $N$-input multiplication protocol (Algorithm~\ref{alg:hierarchical_eval}) achieves information-theoretic security in the sense of Definition~\ref{def:it_security_appendix}.
\end{theorem}

\begin{proof}
The protocol consists of two online layers.

\emph{Layer~1:} By Lemma~\ref{lem:ingroup_security_appendix}, each $\uv_j$ is uniform over $\mathbb{F}_p$ and independent of the group product $\wv_j$.

\emph{Layer~2:} By Lemma~\ref{lem:across_group_security_appendix}, 
Layer~2 performs no openings and thus contributes no additional information to the adversary's view.

A global simulator $\mathsf{SIM}$, given $(\mathcal{C}, \{x_i\}_{i\in\mathcal{C}}, F(\xv))$:
\begin{enumerate}
    \item Sample $\tilde{u}_j \stackrel{\$}{\leftarrow} \mathbb{F}_p$ for all $j\in[g]$ (simulating the public transcript).
\end{enumerate}

The simulated transcript $\{\tilde{u}_j\}$ is uniform over $\mathbb{F}_p^g$, identical to the distribution of $\{u_j\}$ in $\mathsf{REAL}_{\mathcal{C}}^{\Pi}(\xv)$. Thus $\mathsf{SIM}$ output is statistically indistinguishable from $\mathsf{REAL}_{\mathcal{C}}^{\Pi}(\xv)$.

\emph{Remark:} The simulator receives $F(\xv)$ per Definition~\ref{def:it_security_appendix}, but does not use it, since each opened value $\uv_j = \wv_j + \av_j$ is uniformly random over $\mathbb{F}_p$ due to the independent uniform mask $\av_j$ (one-time pad property).
\end{proof}

\begin{theorem}[End-to-end security of MV polynomial evaluation]
\label{thm:end_to_end_security_appendix}
In our construction, the MV polynomial $F(\xv)$ is realized with multiplicative depth~$1$: all required multiplications are performed in parallel, and each multiplication is evaluated by a single invocation of the hierarchical secure multiplication. Under~\eqref{eq:feasibility_appendix}, the secure evaluation of $F(\xv)$ achieves information-theoretic security.
\end{theorem}

\begin{proof}
Linear operations (additions, scalar multiplications) are local and leak no information. Each multiplication uses independent preprocessing masks and is simulatable by Theorem~\ref{thm:hierarchical_security_appendix}. Since all multiplications are parallel (depth~1), the joint view is the product distribution of individual views.

A simulator samples independent uniform masked openings for each multiplication and combines them according to the linear structure of $F(\xv)$.
The output is statistically indistinguishable from $\mathsf{REAL}_{\mathcal{C}}^{\Pi}(\xv)$.
\end{proof}

\paragraph*{Extension to the server's view.}
Under the channel and composition assumptions of Appendix~\ref{appendix:security_prelim}, Theorem~\ref{thm:end_to_end_security_appendix} covers the joint view of the server and any $t$ users. The uploaded degree-$K_jt$ shares of $\uv_j$ are the shares of $[\wv_j]_{K_jt}+[\Av_j]_{K_jt}$, where $[\Av_j]_{K_jt}$ is a fresh sharing with uniformly random non-constant coefficients, so beyond the constant term $\uv_j$ they are uniform. The opened values $\uv_j$ are uniform by Lemma~\ref{lem:ingroup_security_appendix}. The final sharing $[F(\xv)]_t$ is a linear combination of the sharings $[\av_I]_t$ with public coefficients. The term $I=[g]$ enters with coefficient $(-1)^g$  and a fresh degree-$t$ sharing from preprocessing, so the non-constant coefficients of the final sharing polynomial are uniform and independent of the inputs, and the $n$ final shares reveal exactly $F(\xv)$. A simulator given $(\mathcal{C},\{x_i\}_{i\in\mathcal{C}},F(\xv))$ and the public parameters samples uniform opened values, uniform non-constant coefficients for every uploaded sharing, and a uniform degree-$t$ polynomial with constant term $F(\xv)$. This output is statistically indistinguishable from the real view. Composition over the $M$ parallel invocations follows the argument of Theorem~\ref{thm:end_to_end_security_appendix}, because each invocation uses independent preprocessing randomness.


\paragraph{Summary}

Under~\eqref{eq:feasibility_appendix}, the hierarchical secure multiplication reveals no information beyond the final output and the corrupted parties' inputs.
In particular, the public transcript is simulatable and independent of honest parties' inputs, while Layer~2 introduces no additional leakage because it performs no openings.

\section{Additional Experimental Details and Results}
\label{appendix:additional_experiment_results}

\subsection{Experimental Setup}
\label{appendix:details_set-up}

\textbf{Datasets.} We validate the proposed method on three benchmark datasets: MNIST~\citep{LeCun1998gradient}, FMNIST~\citep{Xiao2017fashion}, and CIFAR-10~\citep{Krizhevsky2009learning}. MNIST and FMNIST each contain 60,000 training samples and 10,000 test samples, while CIFAR-10 comprises 50,000 training samples and 10,000 test samples.

\textbf{FL Configuration.} We consider $N_t{=}100$ users, each holding an equal number of data samples. Following~\citep{Mcmahan2017}, two classes are randomly assigned to each user to simulate non-IID data distributions. At each global round, a fraction $C \in [0.14, 0.27]$ of users is randomly selected to participate. All experiments were executed on a server with a NVIDIA RTX 3090 GPU. Each experiment is executed three independent trials with distinct random seeds to calculate average metrics and ensure the reproducibility of our results. Hyperparameter settings are summarized in Table~\ref{table_hyper_both}.

\begin{table}[!htb]
\centering
\caption{Hyperparameter settings for all experiments.}
\label{table_hyper_both}
\setlength{\tabcolsep}{1.0pt}
\small
\begin{tabular}{|c|c|c|c|c|}
\hline
\textbf{Method} & \textbf{Dataset} & \textbf{Learning Rate} & \textbf{Batch Size} & \textbf{Local Epochs} \\
\hline
\multirow{3}{*}{Conventional} 
& MNIST & 0.001 & \multirow{3}{*}{100} & \multirow{3}{*}{1} \\
\cline{2-3}
& FMNIST & 0.005 & & \\
\cline{2-3}
& CIFAR-10 & 0.0005 & & \\
\hline
\multirow{3}{*}{Proposed} 
& MNIST & 0.001 & \multirow{3}{*}{100} & \multirow{3}{*}{1} \\
\cline{2-3}
& FMNIST & 0.005 & & \\
\cline{2-3}
& CIFAR-10 & 0.0005 & & \\
\hline
\end{tabular}
\end{table}

\subsection{Additional Experimental Results: Dropout Resilience}
\label{appendix:dropout_results}

\begin{figure}[!htb] 
\centering
\includegraphics[width=0.48\textwidth]{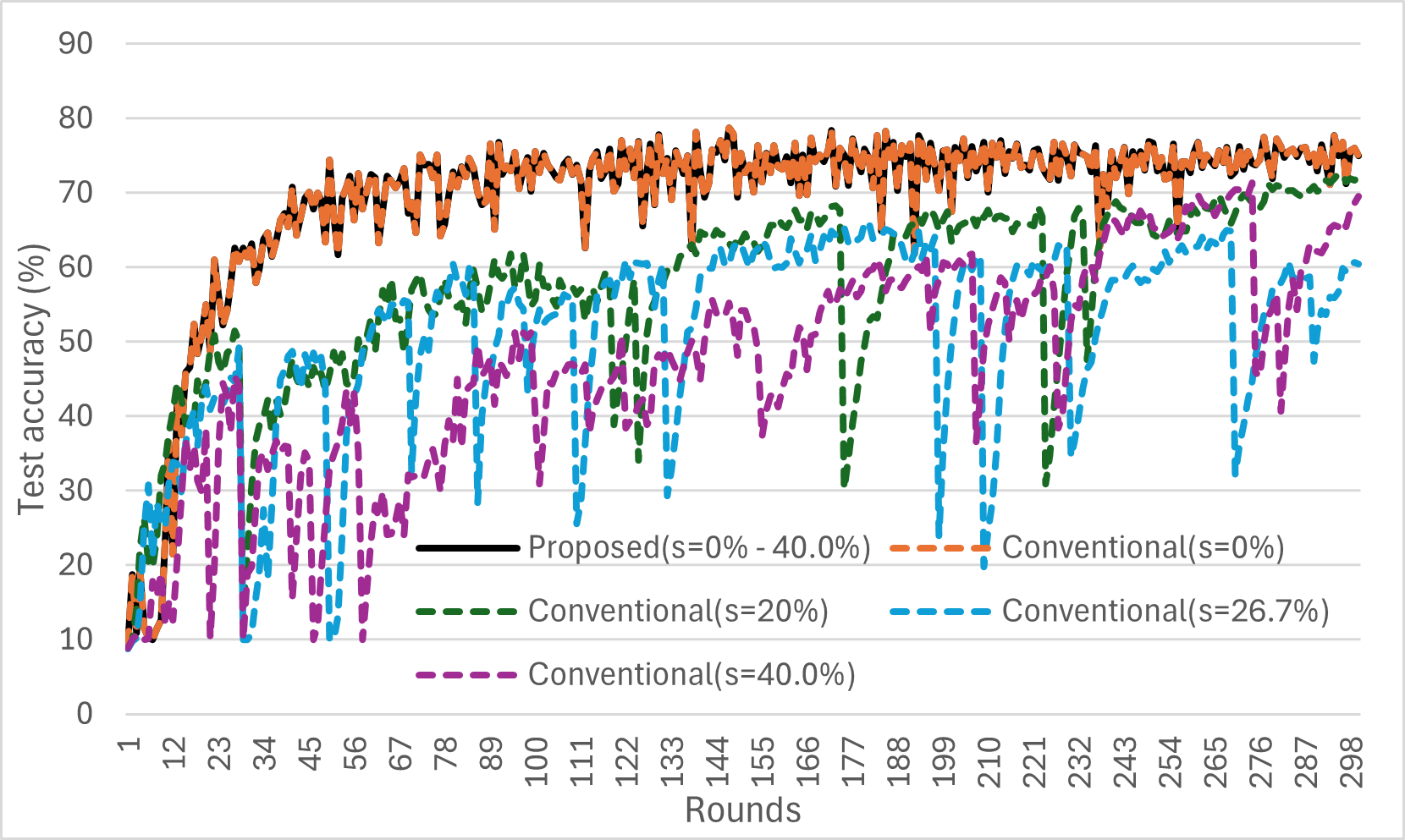}
\caption{Performance under different dropout rates on FMNIST ($C{=}0.15$).}
\label{fig:FMNIST_nonIID_n=15}
\end{figure}

\begin{figure}[!htb] 
\centering
\includegraphics[width=0.48\textwidth]{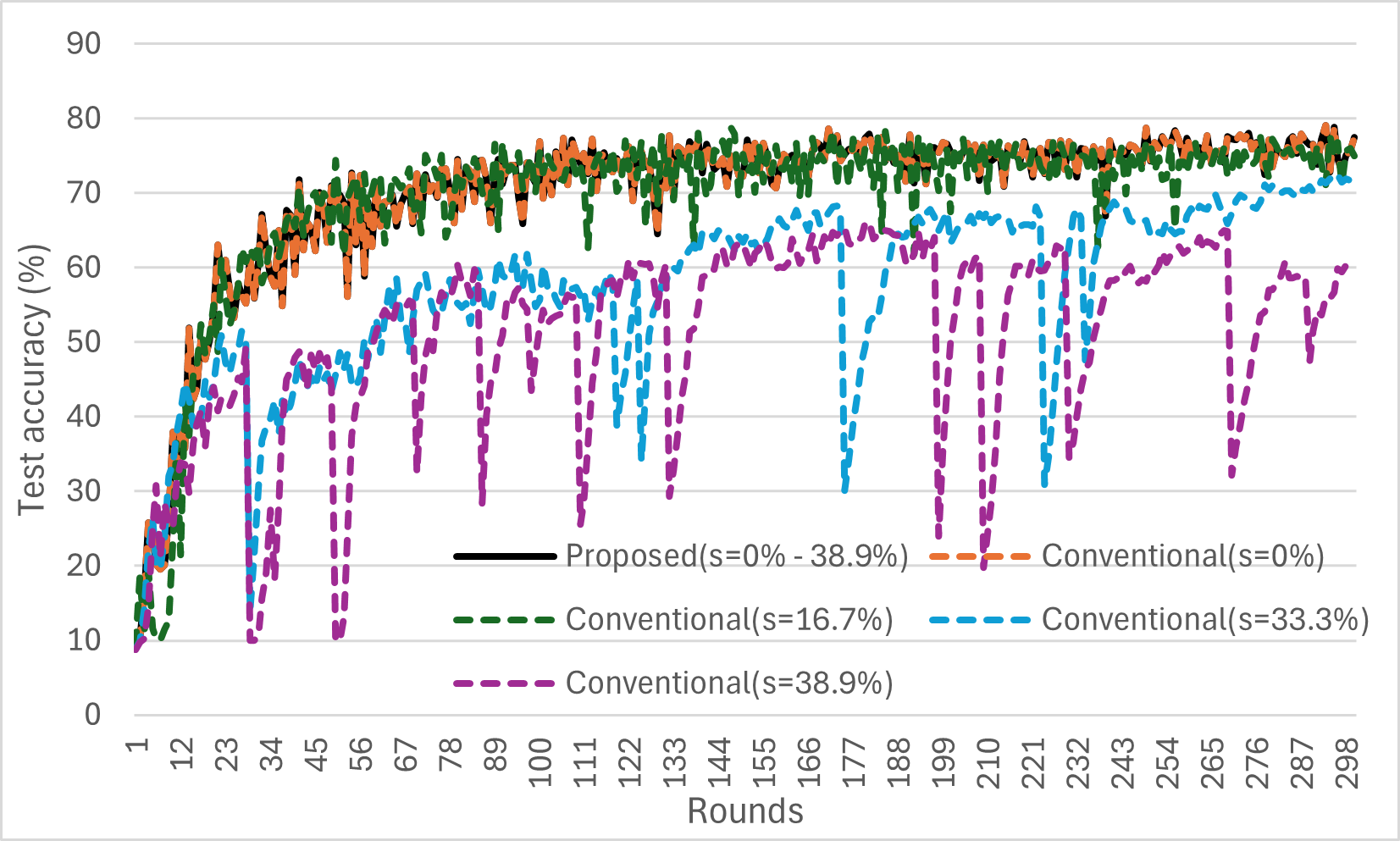}
\caption{Performance under different dropout rates on FMNIST ($C{=}0.18$).}
\label{fig:FMNIST_nonIID_n=18}
\end{figure}

\begin{figure}[!htb] 
\centering
\includegraphics[width=0.48\textwidth]{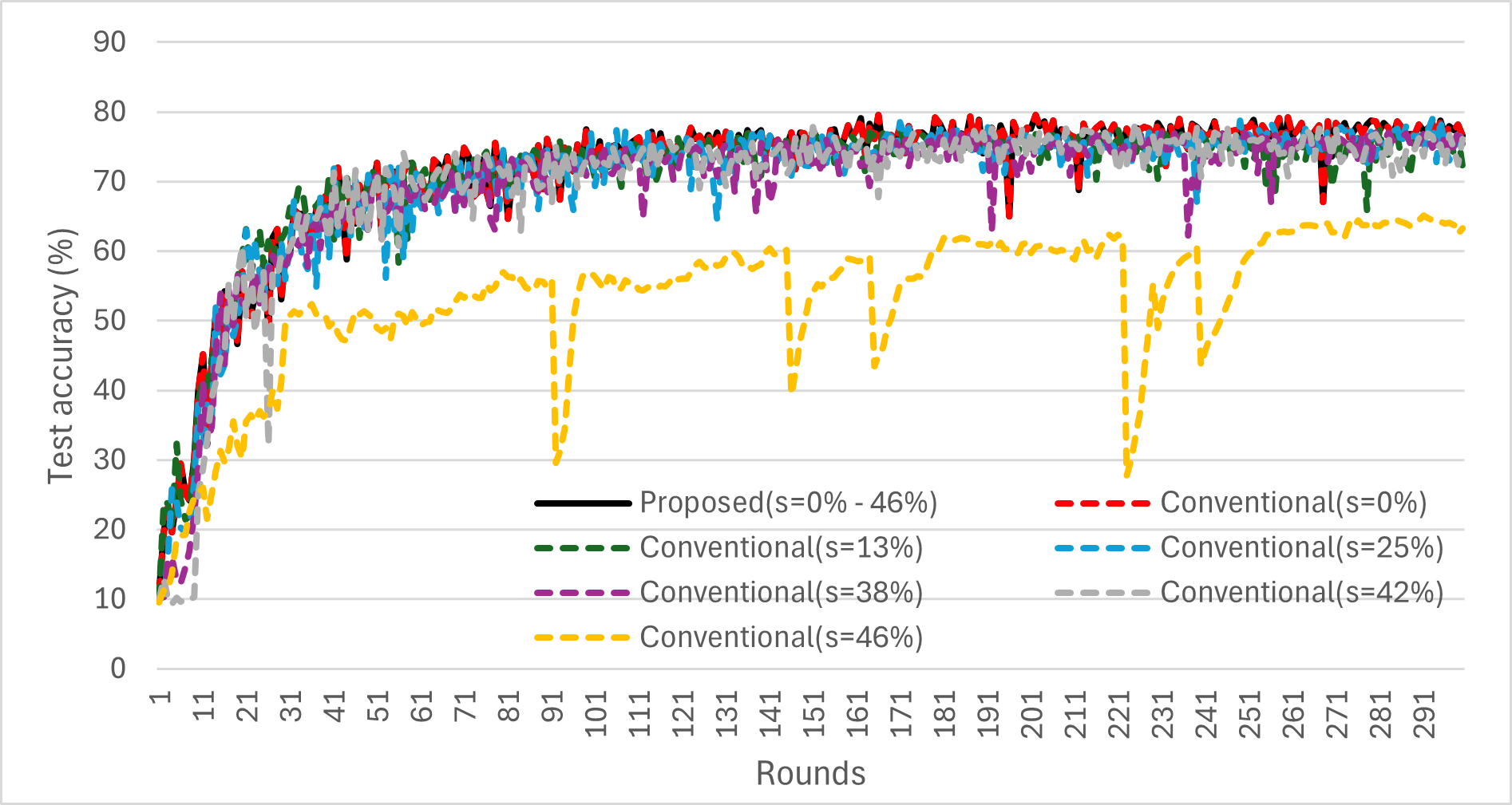}
\caption{Performance under different dropout rates on FMNIST ($C{=}0.21$).}
\label{fig:FMNIST_nonIID_n=21}
\end{figure}

Figures~\ref{fig:FMNIST_nonIID_n=15}--\ref{fig:FMNIST_nonIID_n=21} present additional dropout resilience results on FMNIST with varying numbers of participants ($C \in \{0.15, 0.18, 0.21\}$). Across all configurations, the proposed method maintains consistent accuracy regardless of dropout rate, while conventional \textsc{signSGD-MV}/Hi-SAFE degrades significantly as the dropout rate increases.

\subsection{Additional Experimental Results: Corruption Resilience}
\label{appendix:adversary_results}

\begin{figure}[!htb]
\centering
\includegraphics[width=0.48\textwidth]{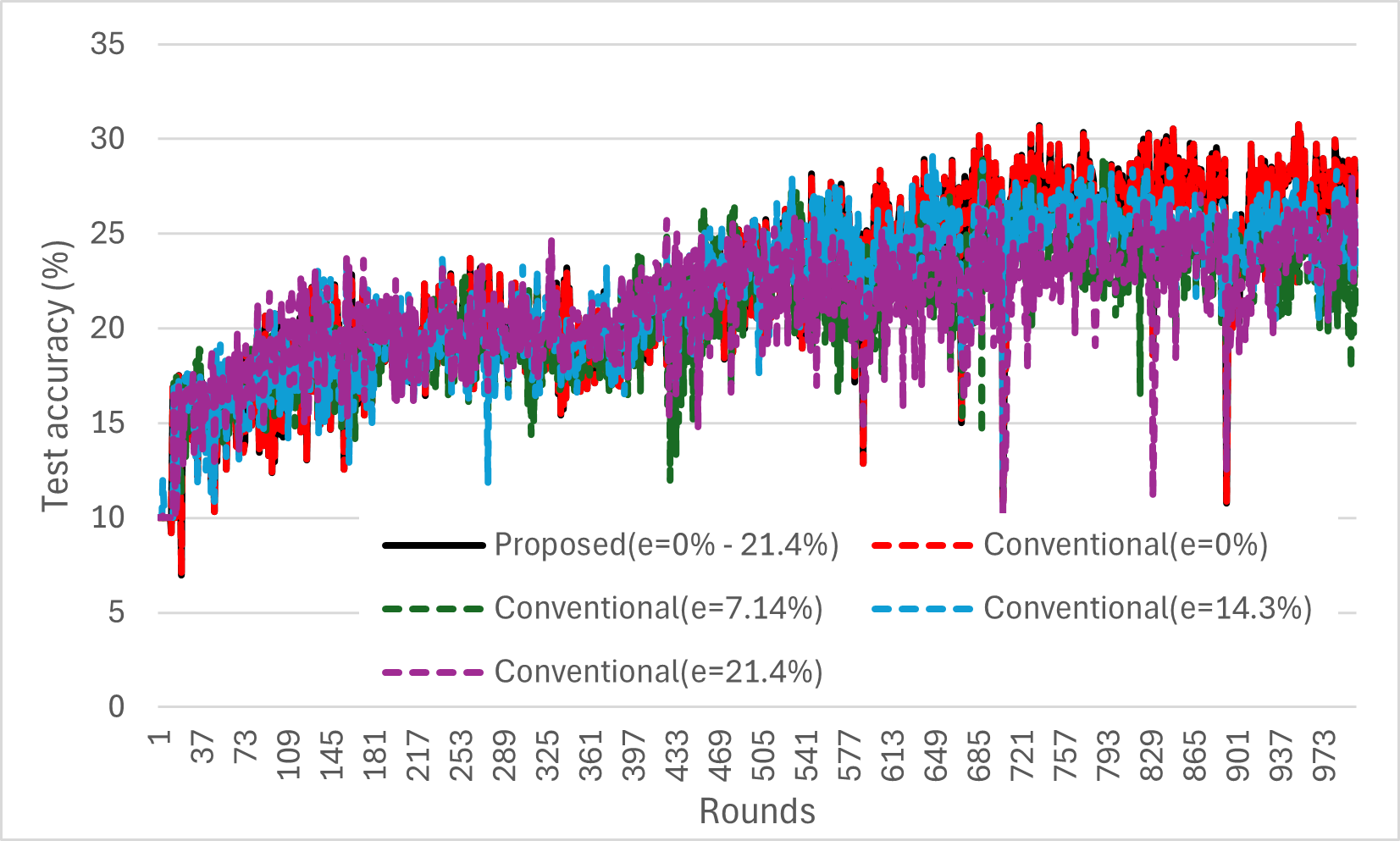}
\caption{Performance under different corruption rates on CIFAR-10 ($C{=}0.14$).}
\label{fig:CIFAR-10_nonIID_n=14_ad}
\end{figure}

\begin{figure}[!htb] 
\centering
\includegraphics[width=0.48\textwidth]{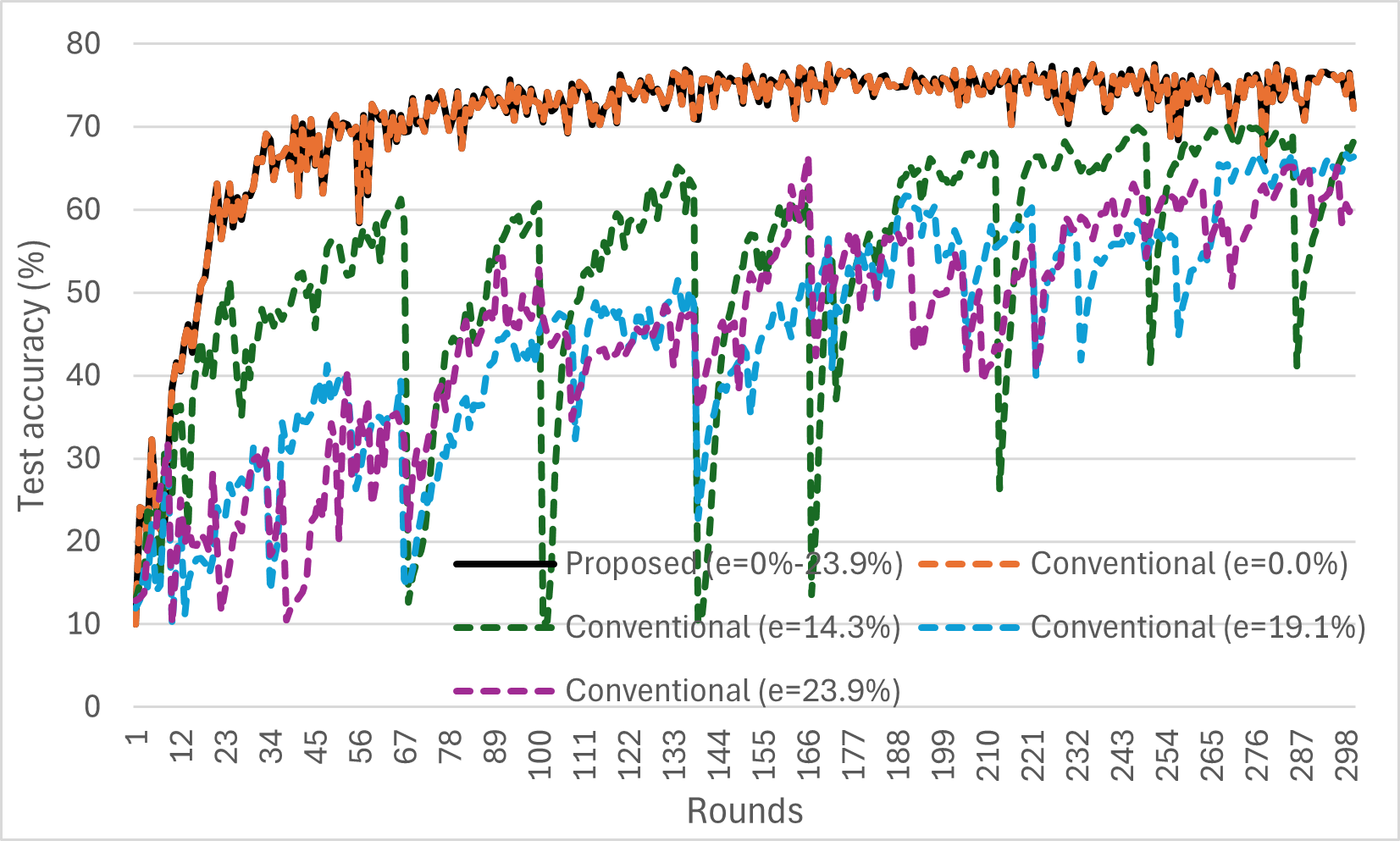}
\caption{Performance under different corruption rates on FMNIST ($C{=}0.21$).}
\label{fig:FMNIST_nonIID_n=21_ad}
\end{figure}

Figures~\ref{fig:CIFAR-10_nonIID_n=14_ad}--\ref{fig:FMNIST_nonIID_n=21_ad} show corruption-resilience results on CIFAR-10 and FMNIST. The proposed method maintains baseline accuracy under all corruption rates within the decoding threshold.

\subsection{Additional Experimental Results: Combined Dropout and Corruption Conditions}
\label{appendix:combined_results}

We provide extended results under simultaneous dropout and corruption conditions across all datasets. These experiments validate that the proposed framework maintains robustness when both threats occur concurrently, which reflects realistic FL deployments.

\begin{figure}[!htb]
\centering
\begin{minipage}[t]{0.48\textwidth}
    \centering
    \includegraphics[width=\linewidth]{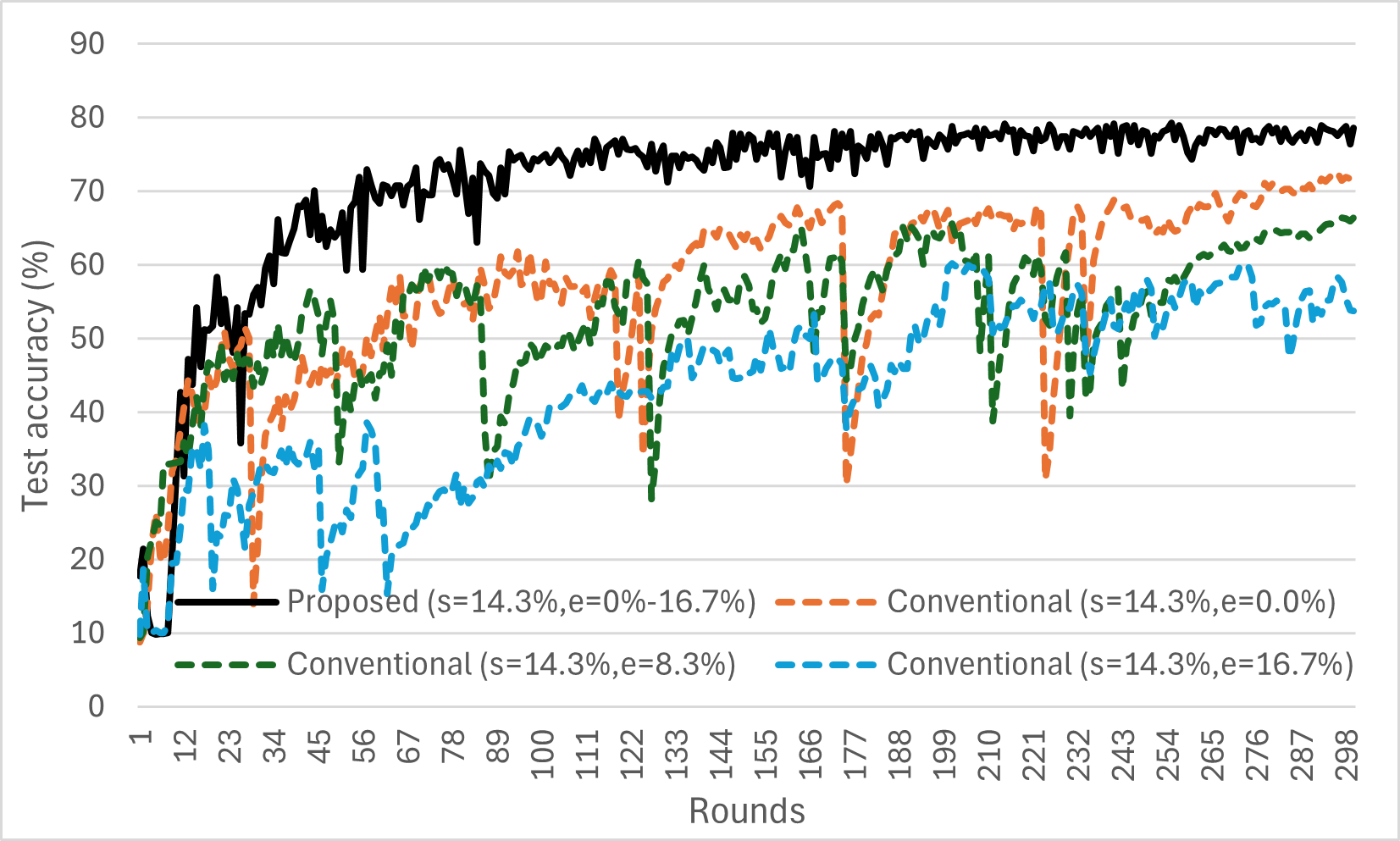}
    \vspace{-0.5cm}
    \caption*{(a) Dropout rate $s = 14.3\%$}
\end{minipage}
\quad
\begin{minipage}[t]{0.48\textwidth}
    \centering
    \includegraphics[width=\linewidth]{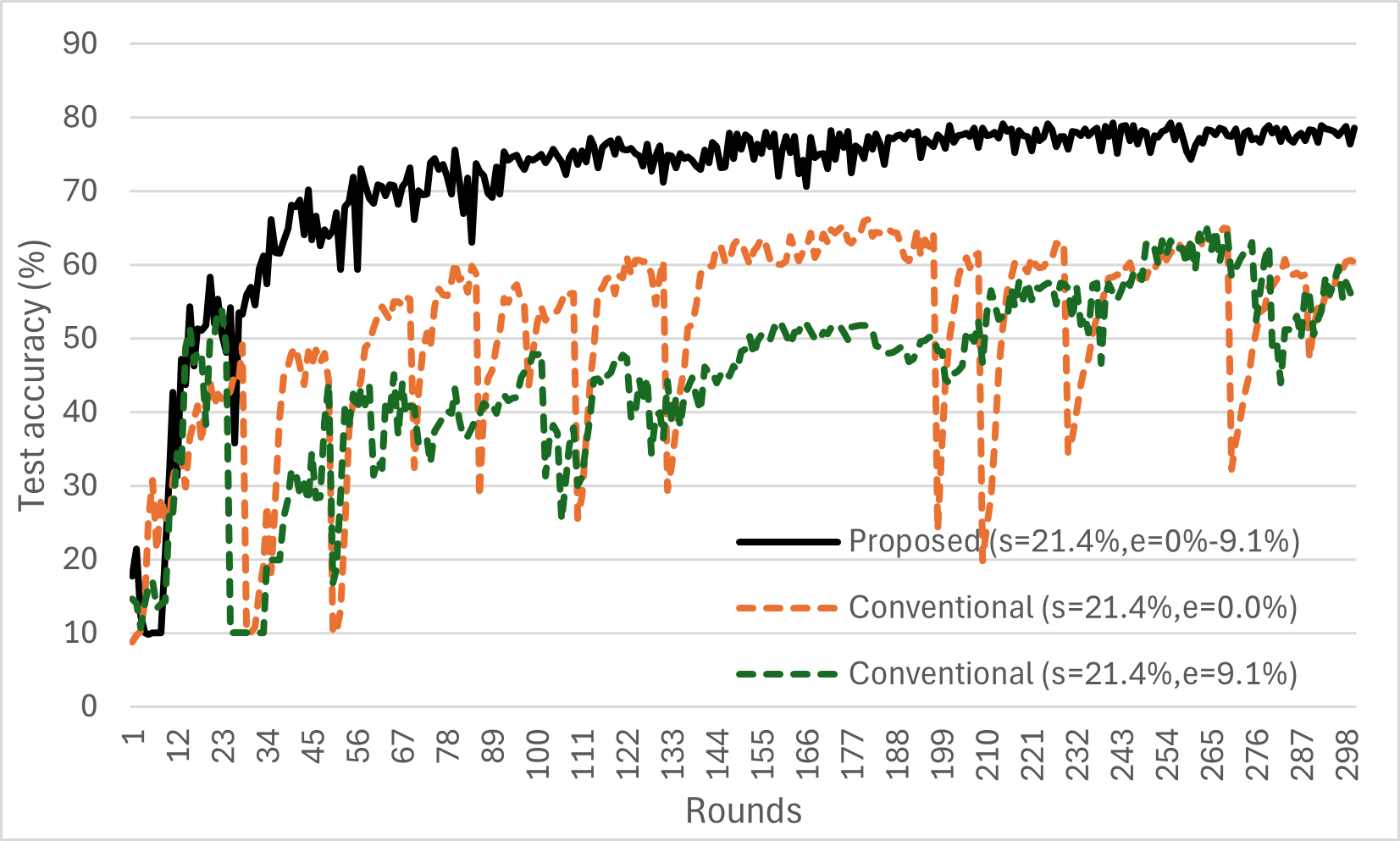}
    \vspace{-0.5cm}
    \caption*{(b) Dropout rate $s = 21.4\%$}
\end{minipage}
\caption{Performance under combined dropout and corruption conditions on FMNIST ($C{=}0.14$).}
\label{fig:FMNIST_nonIID_n14_both}
\end{figure}

\textbf{FMNIST Experimental Results.} 
Figure~\ref{fig:FMNIST_nonIID_n14_both} and Table~\ref{tab:combined_fmnist} present results on FMNIST with $C{=}0.14$ participants under two dropout rates ($s \in \{14.3\%, 21.4\%\}$). As the dropout rate $s$ increases from 14.3\% to 21.4\%, the conventional \textsc{signSGD-MV}/Hi-SAFE accuracy drops significantly from 71.03\% to 57.33\% even without adversaries. When users submitting corrupted shares are introduced, the degradation intensifies further. In contrast, the proposed method consistently achieves 77.82\% accuracy across all conditions, demonstrating up to 24.23 percentage points improvement over the baseline. This robustness stems from the MDS-code-based design that simultaneously handles missing shares (dropout) and corrupted shares (errors). 

\begin{table}[!htb]
\centering
\caption{Test accuracy (\%) under combined dropout and corruption conditions on FMNIST ($C{=}0.14$).}
\label{tab:combined_fmnist}
\setlength{\tabcolsep}{2pt}
\small
\begin{tabular}{|c|ccc|cc|}
\hline
\multirow{2}{*}{\textbf{Method}} & \multicolumn{3}{c|}{$s=14.3\%$} & \multicolumn{2}{c|}{$s=21.4\%$} \\
\cline{2-6}
& $e{=}0\%$ & $e{=}8.3\%$ & $e{=}16.7\%$ & $e{=}0\%$ & $e{=}9.1\%$ \\
\hline
Conventional & 71.03 & 64.88 & 54.39 & 57.33 & 53.59 \\
\textbf{Proposed} & \textbf{77.82} & \textbf{77.82} & \textbf{77.82} & \textbf{77.82} & \textbf{77.82} \\
\hline
Improvement & +6.79 & +12.94 & +23.43 & +20.49 & +24.23 \\
\hline
\end{tabular}
\end{table}

\begin{figure}[!htb] 
\centering
\includegraphics[width=0.48\textwidth]{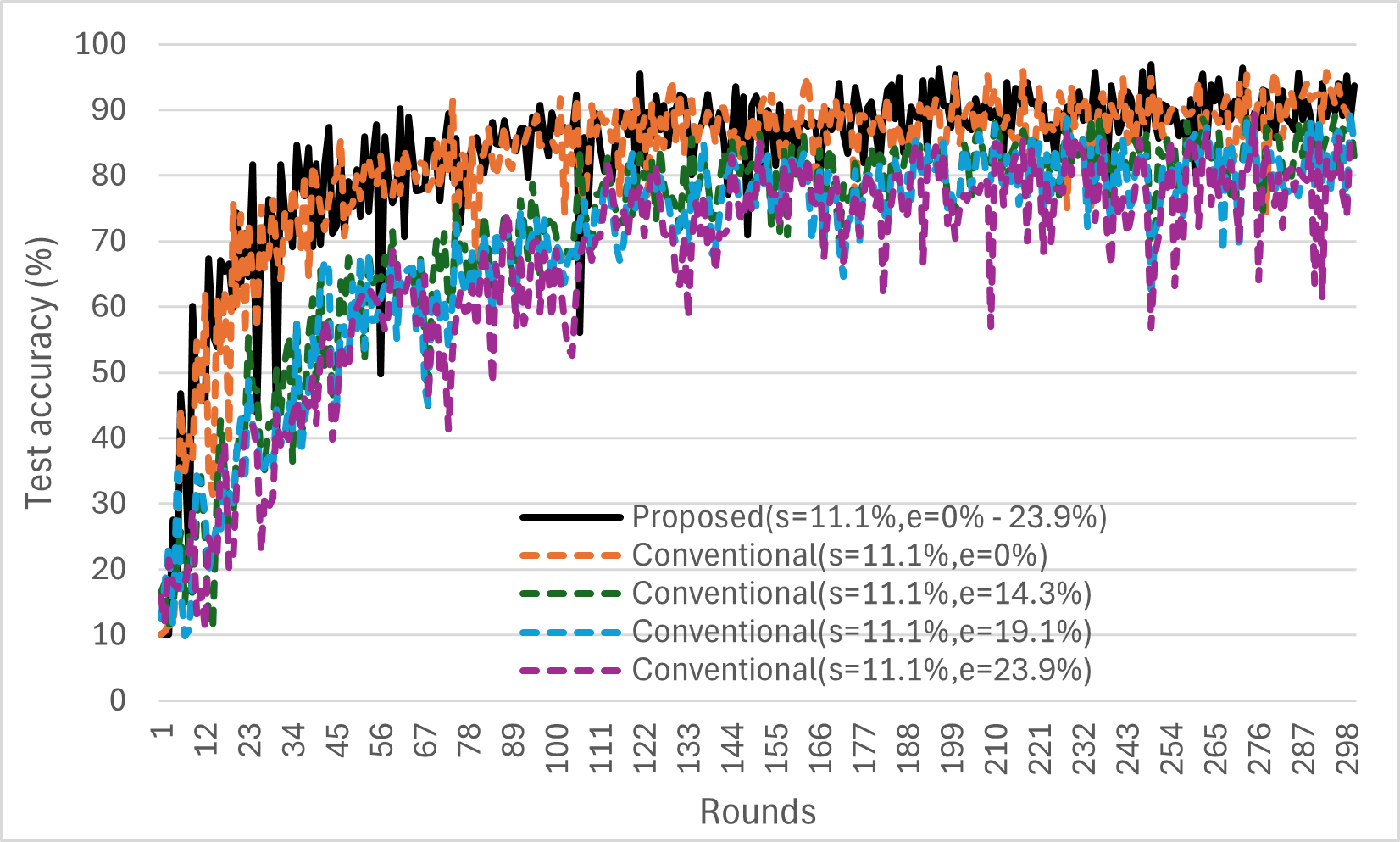}
\caption{Performance under combined dropout and corruption conditions on MNIST ($C{=}0.27$, $s{=}11.1\%$).}
\label{fig:MNIST_nonIID_n=27_both(n=21)}
\end{figure}

Figure~\ref{fig:MNIST_nonIID_n=27_both(n=21)} and Table~\ref{tab:combined_mnist} show results on MNIST with $C{=}0.27$ participants and $s{=}11.1\%$ dropout rate. MNIST, being a relatively simpler dataset, yields higher baseline accuracy for both methods. However, the performance gap widens as corruption rate increases: the conventional \textsc{signSGD-MV}/Hi-SAFE drops from 89.91\% to 81.93\% at $e{=}19.1\%$, while the proposed method maintains 90.49\% accuracy throughout. The 8.56 percentage points gain at high corruption rate confirms that the proposed error-correction mechanism effectively neutralizes malicious updates even when some users have already dropped out.

\begin{table}[!htb]
\centering
\caption{Test accuracy (\%) under combined dropout and corruption conditions on MNIST ($C{=}0.27$, $s{=}11.1\%$).}
\label{tab:combined_mnist}
\setlength{\tabcolsep}{3pt}
\small
\begin{tabular}{|c|c|c|c|}
\hline
\textbf{Method} & $e{=}0\%$ & $e{=}14.3\%$ & $e{=}19.1\%$ \\
\hline
Conventional & 89.91 & 83.60 & 81.93 \\
\textbf{Proposed} & \textbf{90.49} & \textbf{90.49} & \textbf{90.49} \\
\hline
Improvement & +0.58 & +6.89 & +8.56 \\
\hline
\end{tabular}
\end{table}

\begin{figure}[!htb] 
\centering
\includegraphics[width=0.48\textwidth]{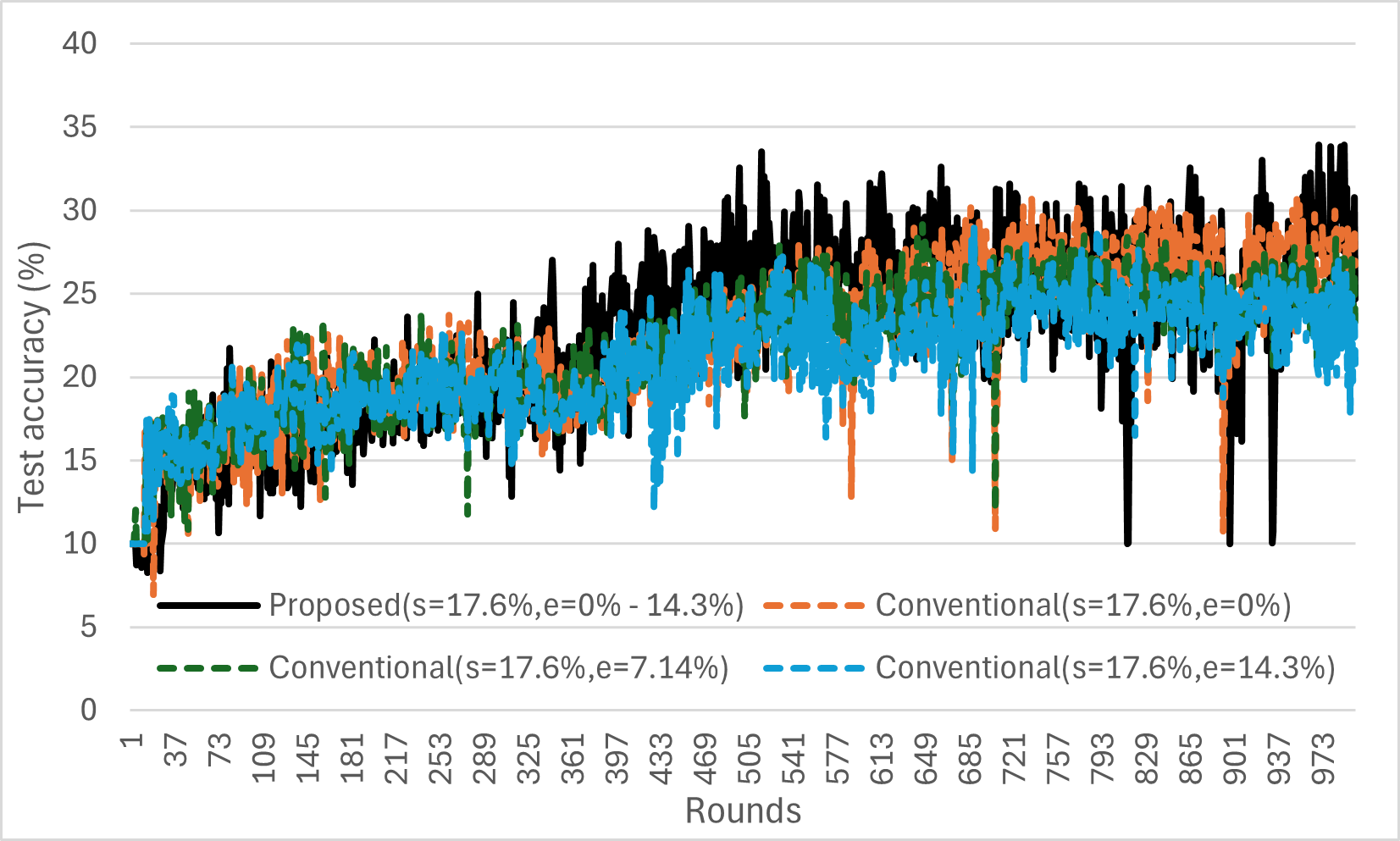}
\caption{Performance under combined dropout and corruption conditions on CIFAR-10 ($C{=}0.17$, $s{=}17.6\%$).}
\label{fig:CIFAR-10_nonIID_n=17_both(n=14)}
\end{figure}

\textbf{CIFAR-10 Experimental Results.} 
Figure~\ref{fig:CIFAR-10_nonIID_n=17_both(n=14)} and Table~\ref{tab:combined_cifar10} present results on CIFAR-10 with $C{=}0.17$ participants and $s{=}17.6\%$ dropout rate. CIFAR-10 poses a more challenging learning task due to its higher complexity, resulting in lower overall accuracy for both methods. As the corruption rate $e$ increases, the conventional \textsc{signSGD-MV}/Hi-SAFE exhibits monotonic degradation from 27.03\% at $e{=}0\%$ to 23.15\% at $e{=}14.3\%$, demonstrating its vulnerability to combined threats. The proposed method, however, maintains stable accuracy at 29.03\% regardless of corruption rate, with the performance gain increasing from 2.00 to 5.88 percentage points as conditions become more severe. These results confirm that the proposed framework provides reliable performance even on complex datasets where baseline methods struggle.

\begin{table}[!htb]
\centering
\caption{Test accuracy (\%) under combined dropout and corruption conditions on CIFAR-10 ($C{=}0.17$, $s{=}17.6\%$).}
\label{tab:combined_cifar10}
\setlength{\tabcolsep}{3pt}
\small
\begin{tabular}{|c|c|c|c|}
\hline
\textbf{Method} & $e{=}0\%$ & $e{=}7.1\%$ & $e{=}14.3\%$ \\
\hline
Conventional & 27.03 & 25.05  & 23.15\\
\textbf{Proposed} & \textbf{29.03} & \textbf{29.03} & \textbf{29.03} \\
\hline
Improvement & +2.00 & +3.98 & +5.88 \\
\hline
\end{tabular}
\end{table}

\subsection{Vote Margin versus Majority Sign under Inference Attacks}
\label{sec:inversion}

This appendix gives preliminary empirical support for the claim of Section~1 that
revealing the aggregated sum, and hence the vote margin, leaks more than revealing
only the majority sign. We compare two disclosures of the same round. The
\emph{margin} disclosure gives the attacker $\sum_i \mathrm{sign}(\mathbf{g}_i)$,
which is what a linear secure aggregation protocol reveals when applied to
sign-based FL. The \emph{sign} disclosure gives only
$\mathrm{sign}\big(\sum_i \mathrm{sign}(\mathbf{g}_i)\big)$, which is the output of
the proposed protocol. As an upper bound on the attack we also report the
\emph{full} disclosure, namely the unquantized gradient sum, which no sign-based
scheme reveals.

\paragraph{Attacks.}
The image attack is the cosine-similarity gradient inversion of
\citet{Geiping2020}. Dummy images are optimized with signed Adam so that the
gradient of the dummy batch matches the disclosed vector in cosine similarity,
with a total-variation prior, for 3,000 steps and 2 restarts. Labels are given to
the attacker in both disclosures so that only the disclosed vector differs.
Reconstructions are matched to the true images by minimum-MSE assignment and
scored by PSNR. The label attack uses the last-layer bias gradient, whose sign is
negative on the classes a user holds. From the margin the attacker reads the
number of users holding each class exactly, from the sign only whether a majority
holds it. We report how many of the 10 classes have their user count recovered
exactly.

\paragraph{Setup.}
Users hold two classes each, as in the non-IID partition of Section~6.1, and
contribute one FMNIST image per user unless stated otherwise. The first
experiment uses a 784-64-10 MLP at initialization with $n\in\{5,10,14\}$ users
and 10 seeds. The second uses the FMNIST CNN of the main experiments with
$n=14$ users ($C=0.14$), at initialization and after 50 rounds of training, and
also with the local batch size 100 of Table~9. All runs are on a single GPU.

\begin{table}[!htb]
\centering
\caption{Gradient inversion on a 784-64-10 MLP, FMNIST, one image per
user, labels given, 10 seeds. PSNR is averaged over seeds. The margin
exceeds the sign in all 10 of 10 seeds for every $n$, and the
Margin$-$Sign column reports the mean gap with its 95\% interval.
Class counts are the number of the 10 classes whose exact number of
holders is recovered from the last-layer bias gradient.}
\label{tab:inversion_mlp}
\setlength{\tabcolsep}{2.5pt}
\footnotesize
\begin{tabular}{ccccccc}
\toprule
& \multicolumn{3}{c}{PSNR (dB)} & & \multicolumn{2}{c}{Exact class counts (of 10)} \\
\cmidrule(lr){2-4} \cmidrule(lr){6-7}
$n$ & Full & Margin & Sign & Margin $-$ Sign & Margin & Sign \\
\midrule
5  & 28.8 & 11.3 & 8.8 & $+2.6\pm1.2$  & 10.0 & 6.5 \\
10 & 21.1 & 11.4 & 9.3 & $+2.1\pm0.9$  & 10.0 & 4.2 \\
14 & 18.7 & 11.3 & 9.1 & $+2.2\pm0.8$  & 10.0 & 2.9 \\
\bottomrule
\end{tabular}
\end{table}

\begin{table}[!htb]
\centering
\caption{Label inference on the FMNIST CNN of Section~6 with $n=14$ users.
With one image per user neither disclosure yields a recognizable reconstruction
(PSNR below 8.3 dB for both), whereas the margin reveals the exact number of
users per class in every trial. With the local batch size 100 of the main
experiments only the label attack is run.}
\label{tab:inversion_cnn}
\footnotesize
\setlength{\tabcolsep}{2.5pt}
\begin{tabular}{lcccc}
\toprule
& & \multicolumn{2}{c}{\makecell{Exact class\\counts (of 10)}} & \makecell{Mean abs.\ error\\(users)} \\
\cmidrule(lr){3-4}
Images/user & Model state & Margin & Sign & Margin / Sign \\
\midrule
1   & initialization   & 10.0 & 2.3 & 0.00 / 1.40 \\
1   & after 50 rounds  & 10.0 & 2.3 & 0.00 / 1.40 \\
100 & initialization   & 10.0 & 0.5 & 0.00 / 2.65 \\
\bottomrule
\end{tabular}
\end{table}

\paragraph{Findings.}
Three observations follow from Tables~\ref{tab:inversion_mlp}
and~\ref{tab:inversion_cnn}. First, on the MLP the margin raises reconstruction
PSNR over the sign by 2.1 to 2.6 dB on average and in every one of the 30 seeds,
and the attacker fits the disclosed vector far better from the margin (cosine
residual 0.26 to 0.30) than from the sign (0.47 to 0.51). Second, the label
attack separates the two disclosures most clearly. The margin reveals the exact
number of users holding each class in every trial for every $n$ and both models,
because the sum of the bias-gradient signs is a direct count. The sign hides this
count, and the number of classes recovered from it falls as $n$ grows, from 6.5
of 10 at $n=5$ to 2.9 at $n=14$ on the MLP and to 0.5 of 10 on the CNN with the
batch size of the main experiments. Third, on the CNN with $n=14$ users the image
attack fails for both disclosures at initialization and after training, so sign
quantization and aggregation over 14 users already remove most pixel-level
information, while the margin still exposes the class distribution of the
participants. These results are preliminary, with a single architecture per
setting and labels given to the attacker, and a broader study with label
inference and larger models is left to future work.

\section{Cost Analysis}
\label{appendix:cost_analysis}

\subsection{Detailed Cost Derivations}
\label{appendix:cost_derivation}

This appendix derives every entry of
Table~\ref{tab:peruser_comm_latency_N40} from first principles. All costs
are per user and per invocation of one $N$-input secure multiplication,
with $C{=}0.40$, $n{=}40$ active users, $p{=}41$ the smallest prime
exceeding $n$, and $N{=}p-1{=}40$.

\paragraph{Accounting rules.}
One field element occupies $\lceil \log_2 p \rceil = 6$ bits. One masked
opening consists of a single element uploaded by each user and the opened
value broadcast back by the server, hence $2\lceil \log_2 p \rceil = 12$
bits of bidirectional communication per user. Online latency is counted
as the number of sequential communication rounds, where openings with no
data dependency execute in the same round. 

Offline computation is counted as the number of two-input DN or Beaver
multiplications performed during preprocessing, and storage as the
number of preprocessed field elements held per user, converted to bits.
Offline communication is accounted under two models. In the
trusted-dealer model, it equals the one-time download of the
preprocessed material, which is exactly the storage column of
Table~\ref{tab:peruser_comm_latency_N40}. In the dealer-free model,
each offline DN multiplication costs $948$ bits per user, namely a
$12$-bit masked opening plus a contribution-sum double sharing of
$4(n{-}1)\lceil\log_2 p\rceil = 936$ bits, so one $N$-input
multiplication incurs $948(2^{g}{-}g{-}1) + 936g$ bits per user,
matching the measured implementation of
Section~\ref{appendix:microbench} when summed over the monomial
degrees. Batched randomness generation can amortize the double-sharing
cost toward the $12(2^{g}{-}g{-}1)$-bit opening cost as a lower bound.
Hi-SAFE generates Beaver triples under computational assumptions using
oblivious-transfer or homomorphic-encryption machinery, so we assign it
no single number and note only that dealer-free triple generation is
not cheaper than dealer-based download.

\paragraph{Hi-SAFE.}
Hi-SAFE evaluates the $N$-input product through a binary multiplication
tree with $N-1 = 39$ Beaver multiplications. Each Beaver multiplication
opens two masked values, giving $2(N-1) = 78$ openings and
$78 \times 12 = 936$ bits of online communication. Multiplications at the
same tree level are parallel but successive levels are sequential, so the
online latency equals the tree depth
$\lceil \log_2 N \rceil = 6$ rounds. Each Beaver triple stores three
field elements, giving $3(N-1) \times 6 = 702$ bits of storage.

\paragraph{Proposed method: communication and latency.}
The $N$ inputs are partitioned into $g = \lceil N/K \rceil$ groups.
Layer~1 performs exactly one masked opening per group, and Layer~2 is a
local linear combination with no interaction, so the online communication
is $12g$ bits. All $g$ openings are mutually independent and execute in
parallel, so the online interaction depth is a single round for every $K$,
against six sequential rounds for the Beaver tree. We report depth rather
than wall-clock latency here, and measured times in Section~\ref{appendix:microbench}.

\paragraph{Proposed method: offline computation.}
The across-group BTE expansion requires the masked subset products
$[\av_I]_t$ for every index set $I \subseteq [g]$ with $|I| \ge 2$, since
singletons are the base masks themselves and the empty set contributes a
public constant. Each subset product is obtained by one DN multiplication
from a product over a smaller set, so the offline multiplication count is
\begin{equation*}
\sum_{r=2}^{g} \binom{g}{r} \;=\; 2^{g} - g - 1 .
\end{equation*}
For $K \in \{4, 5, 8, 10, 20\}$ this gives $g \in \{10, 8, 5, 4, 2\}$ and
$1013$, $247$, $26$, $11$, and $1$ multiplications, respectively.

\paragraph{Proposed method: storage.}
Preprocessed material per user consists of two parts. The subset products
contribute $2^{g}-g-1$ degree-$t$ sharing elements, that is,
$6(2^{g}-g-1)$ bits. In addition, each group holds one double sharing
$([\av_j]_t, [\Av_j]_{K_j t})$ of two elements, contributing $12g$ bits.
The total storage is therefore
\begin{equation*}
6\bigl(2^{g}-g-1\bigr) + 12g \;\; \text{bits},
\end{equation*}
which evaluates to $6198$, $1578$, $216$, $114$, and $30$ bits for
$K \in \{4, 5, 8, 10, 20\}$, matching
Table~\ref{tab:peruser_comm_latency_N40}. The crossover against the
$702$-bit storage of Hi-SAFE occurs between $K{=}5$ and $K{=}8$,
reflecting the exponential dependence on $g$.

\paragraph{Scope of the comparison.}
Both methods are measured on the identical unit of one $N$-input
multiplication, and costs common to both, namely input-share distribution
and final result submission, are excluded here. 
The online columns of Table~\ref{tab:peruser_comm_latency_N40} exclude offline communication by construction, and the offline communication of both methods is made explicit in the accounting rules above under both preprocessing models, so no transmission is silently omitted from the comparison. 
The degree-aware extension to the full MV polynomial at model scale is given in Section~\ref{appendix:fullmodel} below, and both accounts are validated against the implemented protocol in Section~\ref{appendix:microbench}, whose measured online communication coincides exactly with the inclusive totals and whose DN-based distributed preprocessing realizes the offline multiplication counts derived above.


\subsection{Full-Model Cost Analysis}
\label{appendix:fullmodel}
Full evaluation of the MV polynomial invokes one $N_i$-input
multiplication per monomial. At $n{=}40$ and $p{=}41$, the exact degree
set of monomials requiring secure multiplication contains $M{=}19$
degrees, namely
$\{3,5,\dots,19\} \cup \{23,25,\dots,39\} \cup \{40\}$, that is, all odd
degrees from $3$ to $39$ except $21$, whose coefficient vanishes modulo
$41$, together with degree $40$ contributed by the binary tie-breaking
policy. The degree-one and constant terms are evaluated locally on
shares and incur no multiplication cost. Costs are therefore
degree-aware. A degree-$i$ monomial costs $i-1$ Beaver multiplications
and $2(i-1)$ openings in Hi-SAFE, and $g_i=\lceil i/K\rceil$ openings
with $2^{g_i}-g_i-1$ offline two-input multiplications in the proposed
method. Table~\ref{tab:fullmodel_costs} scales the resulting
per-coordinate costs to the FMNIST model with $d{=}28.9$K, which is
representative of the compact on-device models targeted by
bandwidth-constrained cross-device FL, reported in decimal megabytes
with $1~\mathrm{MB}=8\times10^{6}$ bits. All costs are linear in $d$,
so the MNIST ($d{=}3{,}273.5$K) and CIFAR-10 ($d{=}10{,}402.5$K) totals
follow by scaling with factors of approximately $113$ and $360$,
respectively, while every reduction percentage is independent of $d$.
The latency column is omitted since it remains $6$ rounds for Hi-SAFE
and $1$ round for the proposed method independently of $d$.

\begin{table}[!htb]
\centering
\caption{Per-user, per-round cost of evaluating the full MV polynomial
on the FMNIST model ($C{=}0.40$, $d{=}28.9$K, $M{=}19$ monomials,
degree-aware accounting), excluding costs common to both methods.
Percentages indicate the change relative to Hi-SAFE.}
\label{tab:fullmodel_costs}
\setlength{\tabcolsep}{3pt}
\small
\begin{tabular}{lccc}
\toprule
Method & \makecell{Online Comm.\\(MB)} & \makecell{Offline Comp.\\(\# 2-input mults)} & \makecell{Storage\\(MB)} \\
\midrule
Hi-SAFE & 34.6 & $1.15\times10^{7}$ & 25.9 \\
\midrule
$K{=}4$  & 4.9 ($\downarrow$85.8\%) & $1.42\times10^{8}$ & 111.5 ($\uparrow$329.7\%) \\
$K{=}5$  & 3.9 ($\downarrow$88.7\%) & $3.77\times10^{7}$ & 32.1 ($\uparrow$23.9\%) \\
$K{=}8$  & 2.6 ($\downarrow$92.4\%) & $5.49\times10^{6}$ & 6.8 ($\downarrow$73.9\%) \\
$K{=}10$ & 2.2 ($\downarrow$93.7\%) & $2.51\times10^{6}$ & 4.1 ($\downarrow$84.4\%) \\
$K{=}20$ & 1.3 ($\downarrow$96.4\%) & $2.89\times10^{5}$ & 1.5 ($\downarrow$94.3\%) \\
\bottomrule
\end{tabular}
\end{table}

Including the costs common to both methods, counted bidirectionally
through the relaying server, adds
$2(n-1)\lceil\log_2 p\rceil + 12 = 480$ bits per coordinate to each
method for input sharing and the final share opening. Under this
inclusive accounting the per-coordinate totals, $1836$, $1560$, $1212$,
$1080$, and $828$ bits for $K \in \{4,5,8,10,20\}$, coincide exactly
with the communication measured by the implemented protocol in
Section~\ref{appendix:microbench}, confirming that the analytic model
and the implementation account for every transmitted field element
identically. On FMNIST, the inclusive total is $36.3$~MB for Hi-SAFE
against $3.0$~MB for the proposed method at $K{=}20$, a $91.8\%$
reduction.

Two observations follow. First, the online communication gap remains
decisive at full scale. On FMNIST, Hi-SAFE requires $34.6$~MB per user
per round while the proposed method with $K{=}20$ requires $1.3$~MB,
and the same ratio carries over to larger models, for instance
$3.9$~GB against $142$~MB on MNIST. Second, the offline storage
crossover of Table~\ref{tab:peruser_comm_latency_N40} persists at model
scale, with moderate-to-large $K$ dominating Hi-SAFE on every metric
simultaneously, so the design guideline of
Section~\ref{sec:hierarchical_feasibility} applies verbatim.

\paragraph{Cumulative cost over rounds.}
Because preprocessing masks are one-time, every per-round cost accumulates
linearly in the number of rounds $T$. Table~\ref{tab:cumulative}
multiplies the per-user, per-round costs of Table~\ref{tab:fullmodel_costs}
and Section~\ref{appendix:microbench} by $T$ for the FMNIST model. The
dealer-free offline communication is reported alongside the dealer-model
download (the preprocessing material column) so that both preprocessing
models are visible. The dealer-free figure is dominated by the naive
contribution-sum generation of double sharings, which batched randomness
generation can reduce as noted in Section~\ref{appendix:cost_derivation}.

\begin{table}[!htb]
\centering
\caption{Cumulative per-user cost over $T$ rounds on the FMNIST model
($d{=}28.9$K, $n{=}40$, inclusive online accounting of this section).
Hi-SAFE uses the monomial-wise Beaver accounting above. Dealer-free
offline communication is the measured cost of Table~\ref{tab:microbench_offline}
scaled to $d$ and $T$.}
\label{tab:cumulative}
\setlength{\tabcolsep}{3pt}
\small
\begin{tabular}{lcccc}
\toprule
Method & $T$ & \makecell{Online\\Comm.} & \makecell{Preprocessing\\Material} & \makecell{Dealer-free\\Offline Comm.} \\
\midrule
Hi-SAFE           & 100 & 3.63 GB  & 2.59 GB & not reported \\
Proposed, $K{=}8$  & 100 & 0.44 GB  & 0.68 GB & 85.7 GB \\
Proposed, $K{=}20$ & 100 & 0.30 GB  & 0.15 GB & 13.2 GB \\
\midrule
Hi-SAFE           & 300 & 10.90 GB & 7.78 GB & not reported \\
Proposed, $K{=}8$  & 300 & 1.31 GB  & 2.03 GB & 257.1 GB \\
Proposed, $K{=}20$ & 300 & 0.90 GB  & 0.44 GB & 39.7 GB \\
\bottomrule
\end{tabular}
\end{table}

\paragraph{Deployment considerations.}
Three points put these absolute costs in perspective. First, the
per-coordinate online cost of $828$ bits is the price of exact,
information-theoretically private evaluation of a nonlinear decision
rule. Every secure aggregation protocol pays a per-coordinate overhead
that scales linearly in $d$, and among methods that reveal only the
exact MV output, the proposed design reduces the per-coordinate total
of the only existing baseline from $10{,}056$ to $828$ bits, a
$12.1\times$ smaller multiplier. Second, the framework is orthogonal to
gradient sparsification, which is commonly combined with sign-based FL.
When only the top-$k$ coordinates are aggregated per round, all costs
scale with $k$ rather than $d$. For instance, aggregating $1\%$ of the
MNIST coordinates costs $3.4$~MB per user per round at $K{=}20$. Third,
the offline material is input-independent and can be generated and
downloaded during idle periods, as in standard offline/online MPC
deployments, so the single-round online phase remains the only
latency-critical component.

\subsection{Implementation-Level Microbenchmarks}
\label{appendix:microbench}

To complement the accuracy results, we implemented the complete
protocol, including Shamir input sharing, DN-based distributed
generation of all preprocessing material, the hierarchical
multiplication of Algorithm~\ref{alg:hierarchical_eval}, and a
Berlekamp--Welch error-and-erasure decoder for every robust opening,
and measured it at the configuration of
Table~\ref{tab:peruser_comm_latency_N40}, namely $n{=}40$ active users
with $p{=}41$ and $t{=}1$. No trusted dealer is assumed. Double
sharings are produced by summing contributions shared by every user,
and subset products are computed through DN multiplications batched by
subset size. All numbers are per coordinate and are averaged over 30
independent trials with 95\% confidence intervals. A fixed random seed
makes all communication, round, and failure-rate entries exactly
reproducible with the code in the supplementary material, while
wall-clock timings vary with the execution environment. Per-round
totals scale linearly with the model dimension $d$, and coordinates
can be processed in parallel. Users submitting corrupted shares
replace every transmitted element with a uniformly random field
element, and erased users transmit nothing after the input-sharing
phase, matching the threat model of Section~\ref{sec:threat_model}.
Preprocessing is executed among the full active set ahead of the
round, so threats are injected in the online phase.

\paragraph{Distributed offline preprocessing.}
Table~\ref{tab:microbench_offline} reports the measured cost of the
dealer-free offline phase. Each double sharing costs
$4(n{-}1)\lceil\log_2 p\rceil = 936$ bits per user, and each DN
multiplication adds one opening, so the offline communication is
$948\sum_i(2^{g_i}{-}g_i{-}1) + 936\sum_i g_i$ bits per user over the
monomial degrees, which the measurements match exactly, for instance
$36{,}624$ bits at $K{=}20$. The offline phase completes in
$g_{\max}$ rounds, one parallel double-sharing round plus
$g_{\max}{-}1$ multiplication rounds batched by subset size, and its
wall-clock cost decays sharply with $K$, from $4.16$\,s at $K{=}4$ to
$58$\,ms at $K{=}20$. Since this material is input-independent, it can
be generated during idle periods, and the offline computation counts
match the analytic model of Section~\ref{appendix:cost_derivation}
exactly.

\begin{table}[!htb]
\centering
\caption{Measured cost of DN-based distributed offline preprocessing
per coordinate ($n{=}40$, $p{=}41$, $t{=}1$). Communication and round counts are deterministic. Rounds
comprise one parallel double-sharing round plus $g_{\max}{-}1$
multiplication rounds batched by subset size.}
\label{tab:microbench_offline}
\setlength{\tabcolsep}{4pt}
\footnotesize
\begin{tabular}{lccc}
\toprule
$K$ & Wall-clock (ms) & Comm.\ (bits) & Rounds \\
\midrule
4  & $4164.8 \pm 38.8$ & 4768032 & 10 \\
5  & $1178.4 \pm 15.8$ & 1319484 & 8  \\
8  & $226.2 \pm 2.0$   & 237216  & 5  \\
10 & $138.9 \pm 2.9$   & 129276  & 4  \\
20 & $58.1 \pm 0.7$    & 36624   & 2  \\
\bottomrule
\end{tabular}
\end{table}

\paragraph{Group-size trade-off in online wall-clock time.}
Table~\ref{tab:microbench_k} reports the measured online time and
communication across group sizes. Communication decreases
monotonically with $K$, from 1836 to 828 bits per user including input
sharing, coinciding exactly with the inclusive accounting of
Section~\ref{appendix:fullmodel}. Wall-clock time, however, exhibits a
crossover. Layer-2 combination shrinks exponentially as $K$ grows
because the number of subset terms is $O(2^g)$, falling from
14.2\,ms at $K{=}4$ to 0.2\,ms at $K{=}20$, while Layer-1 decoding
grows with $K$ because each opening reconstructs a degree-$Kt$
sharing, rising from 5.3\,ms to 19.5\,ms. The total online time is
therefore minimized at moderate group sizes, with $K{=}8$ achieving
7.9\,ms in our measurements. Together with
Table~\ref{tab:microbench_offline}, this refines the design guideline
of Section~\ref{sec:hierarchical_feasibility}. Online communication
and offline cost favor the largest feasible $K$ while online
computation favors an intermediate $K$, and deployments can select the
operating point according to which resource binds.

\begin{table}[!htb]
\centering
\caption{Measured per-coordinate online microbenchmark for $n{=}40$,
$p{=}41$, $t{=}1$. Total is the
sum of Layer-1 masked openings with robust decoding and local Layer-2
combination. Communication counts every transmitted field element,
including input sharing.}
\label{tab:microbench_k}
\setlength{\tabcolsep}{2.5pt}
\footnotesize
\begin{tabular}{lcccc}
\toprule
$K$ & Layer 1 (ms) & Layer 2 (ms) & Total (ms) & Comm.\ (bits) \\
\midrule
4  & $5.26 \pm 0.25$  & $14.23 \pm 0.39$ & $19.49 \pm 0.47$ & 1836 \\
5  & $5.49 \pm 0.21$  & $3.96 \pm 0.16$  & $9.44 \pm 0.26$  & 1560 \\
8  & $7.16 \pm 0.13$  & $0.75 \pm 0.09$  & $7.91 \pm 0.16$  & 1212 \\
10 & $8.98 \pm 0.25$  & $0.41 \pm 0.01$  & $9.40 \pm 0.25$  & 1080 \\
20 & $19.50 \pm 0.35$ & $0.15 \pm 0.01$  & $19.65 \pm 0.35$ & 828  \\
\bottomrule
\end{tabular}
\end{table}

\paragraph{Empirical validation of the decoding threshold.}
Table~\ref{tab:microbench_es} sweeps the corruption and erasure counts
across the analytic boundary $2e+s \le d_{\min}-1$ with
$d_{\min}=n-Kt=20$. The implemented decoder recovers the exact MV
output with zero failures in every within-threshold configuration,
including the boundary points $(e,s)=(0,19)$, $(5,9)$, and $(9,1)$
that satisfy $2e+s=19$ with equality. One step beyond the boundary, at
$2e+s=20$, the failure rate jumps to between 0.87 and 1.00, where the
below-one entries reflect trials in which the propagated garbage value
coincided with the correct sign by chance. These measurements confirm
that the robustness results of Section~\ref{sec:main_results} arise
from an implemented decoder operating at its coding-theoretic limit
rather than from an idealized decoding assumption.

\begin{table}[!htb]
\centering
\caption{Measured decoding failure rate over 30 trials for $n{=}40$,
$K{=}20$, $t{=}1$, hence $d_{\min}{=}20$. The empirical boundary
matches the analytic threshold $2e+s \le d_{\min}-1 = 19$ exactly.}
\label{tab:microbench_es}
\setlength{\tabcolsep}{5pt}
\footnotesize
\begin{tabular}{ccccc}
\toprule
$e$ & $s$ & $2e{+}s$ & Within threshold & Failure rate \\
\midrule
0  & 0  & 0  & yes & 0.00 \\
0  & 10 & 10 & yes & 0.00 \\
0  & 19 & 19 & yes & 0.00 \\
0  & 20 & 20 & no  & 1.00 \\
5  & 0  & 10 & yes & 0.00 \\
5  & 9  & 19 & yes & 0.00 \\
5  & 10 & 20 & no  & 0.87 \\
9  & 1  & 19 & yes & 0.00 \\
10 & 0  & 20 & no  & 0.93 \\
\bottomrule
\end{tabular}
\end{table}

\paragraph{Decoding latency under threat load.}
Table~\ref{tab:microbench_latency} measures Layer-1 wall-clock time as
the threat load grows. Latency is governed primarily by the number of
errors, increasing from 18.9\,ms in the benign case to 473.2\,ms at
$e{=}9$, because the Berlekamp--Welch decoder must search over
candidate error counts and solve one linear system per candidate.
Erasures are comparatively cheap since their positions are known, as
the $(5,9)$ configuration incurs roughly one third of the latency of
the $(9,0)$ configuration despite a larger total threat load. This
asymmetry gives empirical support to the design rule of
Section~\ref{sec:dropout_resilience}: choosing a smaller privacy
threshold $t$ enlarges $d_{\min}$ and keeps the expected error load
far below the correction limit, which in turn keeps decoding latency
near the benign-case cost.

\begin{table}[!htb]
\centering
\caption{Layer-1 wall-clock time under increasing threat load
($n{=}40$, $K{=}20$, $t{=}1$). Decoding
cost is dominated by the number of injected errors $e$, whereas
erasures at known positions only shrink the linear system.}
\label{tab:microbench_latency}
\setlength{\tabcolsep}{9pt}
\small
\begin{tabular}{ccc}
\toprule
$(e, s)$ & $2e{+}s$ & Layer 1 (ms) \\
\midrule
$(0, 0)$ & 0  & $18.93 \pm 0.21$  \\
$(3, 5)$ & 11 & $103.13 \pm 1.25$ \\
$(5, 9)$ & 19 & $173.05 \pm 1.37$ \\
$(9, 0)$ & 18 & $473.19 \pm 5.47$ \\
\bottomrule
\end{tabular}
\end{table}

\subsection{Privacy Threshold and the Cost Trade-off}
\label{app:threshold-tradeoff}

The online columns of Table~\ref{tab:peruser_comm_latency_N40} depend only on the number of
groups $g$, whereas the achievable privacy level depends on
$K$ through the feasibility condition $t < n/K$. Table~\ref{tab:threshold}
makes this coupling explicit at $n=40$. The headline figure
of 97.4\% at $K{=}20$ corresponds to the minimum threshold
$t=1$. When a deployment requires a stronger threshold, for
instance $t=9$, which is close to $n/4$, the feasibility
condition limits the group size to $K \le 4$ and the online
communication reduction is 87.2\% rather than 97.4\%. The
online communication and latency values hold verbatim at
every feasible $t$ for a given $K$, so the cost of a
stronger threshold is paid entirely in offline computation
and storage.

\begin{table}[!htb]
\centering
\caption{Maximum privacy threshold and resulting minimum distance for each group size at $n=40$. Reduction is the online communication saving relative to Hi-SAFE.}
\label{tab:threshold}
\setlength{\tabcolsep}{3.5pt}
\small
\begin{tabular}{ccccc}
\toprule
$K$ & Max.\ $t$ & $d_{\min}=n-Kt$ & Online Comm.\ (bits) & Reduction \\
\midrule
4  & 9 & 4  & 120 & 87.2\% \\
5  & 7 & 5  & 96  & 89.7\% \\
8  & 4 & 8  & 60  & 93.6\% \\
10 & 3 & 10 & 48  & 94.9\% \\
20 & 1 & 20 & 24  & 97.4\% \\
\bottomrule
\end{tabular}
\end{table}

\subsection{Full-Round Wall-Clock Measurement}
\label{sec:fullround}

To complement the per-coordinate microbenchmarks of Section~G.3, we measured
one complete aggregation round on all $d{=}28.9$K coordinates of the FMNIST
model at the configuration of Table~4 ($n{=}40$, $p{=}41$, $t{=}1$,
$M{=}19$ monomials). All $d$ coordinates are processed as a batch of 4{,}096
coordinates per operation, which is how a deployment would run the protocol
since coordinates are independent. The per-coordinate figures of
Section~G.3 come from the scalar reference implementation and are dominated
by interpreter overhead; they serve as upper bounds, and the batched
implementation used here is about two orders of magnitude faster per
coordinate. Hi-SAFE is implemented in the same harness with its $n$-of-$n$
additive sharing in the online phase (reconstruction by summation, no
tolerance to missing shares), standard Beaver multiplication with two masked
openings per multiplication, and a binary multiplication tree of depth
$\lceil\log_2 i\rceil$ for a degree-$i$ monomial. Both methods generate their
preprocessing material without a dealer. The proposed method uses DN-based
double sharings and subset products as in Section~G.3. For Hi-SAFE we
generate $a$ and $b$ by contribution-sum Shamir sharings and $c=ab$ by one
DN multiplication, then convert each triple locally into additive form by
Lagrange coefficients; since any dealer-free triple generation performs at
least one secure multiplication per triple and DN at $t{=}1$ is the cheapest
information-theoretic instantiation, this is a lower bound on the cost of
the OT- or HE-based triple generation used by the original Hi-SAFE.

All timings are CPU-only on a single core, the conservative proxy for a
resource-constrained client; running on all cores changed every entry by
less than 2\%, since the modular integer arithmetic does not benefit from
multithreading. User columns report the per-user CPU time, obtained by
computing the work of all $n$ users as one batch and dividing by $n$, and
server columns report the server CPU time for reconstruction. Communication
is counted per user and matches the inclusive accounting of Section~G.2
exactly. Online rounds count every sequential communication round of the
round, namely input sharing, the multiplication openings (1 for the proposed
method, 6 for Hi-SAFE, which is the 83.3\% reduction of Table~4) and the final
reconstruction, so the two common rounds are included on both sides. For
reference, one local training epoch of the same model (480 samples, batch
size 100) costs $0.264 \pm 0.003$\,s per user on the same core and
$0.025$\,s on an RTX~3090.

\begin{table*}[!htb]
\centering
\caption{Measured per-user, per-round cost of a complete aggregation round on
all $d{=}28.9$K FMNIST coordinates ($n{=}40$, $p{=}41$, $t{=}1$, single CPU
core, 10 trials, mean $\pm$ 95\% CI; Hi-SAFE online columns from a 5-trial rerun with additive
sharing). Offline preprocessing is dealer-free for
both methods; for Hi-SAFE it is the DN lower bound described in the text.
Online rounds include input sharing and the final reconstruction (2 common
rounds) in addition to the multiplication openings (1 vs.\ 6). Network latency
is not measured and adds approximately rounds$\times$RTT. One local training
epoch costs $0.264$\,s per user on the same core.}
\label{tab:fullround}
\setlength{\tabcolsep}{1pt}
\footnotesize
\begin{tabular}{l|cccc|cccc}
\toprule
& \multicolumn{4}{c|}{Offline (dealer-free)} & \multicolumn{4}{c}{Online} \\
Method & User (s) & Server (s) & Comm.\ (MB) & Rounds &
User (s) & Server (s) & Comm.\ (MB) & Rounds \\
\midrule
Hi-SAFE & $24.62 \pm 0.46$ & $7.33 \pm 0.15$ & 2719.1 & 2 &
$0.518 \pm 0.001$ & $0.718 \pm 0.003$ & 36.38 & 8 \\
Proposed $K{=}8$ & $8.03 \pm 0.04$ & $3.49 \pm 0.03$ & 858.1 & 5 &
$0.255 \pm 0.001$ & $1.62 \pm 0.04$ & 4.38 & 3 \\
Proposed $K{=}20$ & $1.67 \pm 0.00$ & $0.18 \pm 0.00$ & 132.5 & 2 &
$0.119 \pm 0.000$ & $1.42 \pm 0.01$ & 3.00 & 3 \\
\midrule
Proposed $K{=}8$, $s{=}8$ (20\% dropout) & $8.01 \pm 0.02$ & $3.47 \pm 0.01$ & 858.1 & 5 &
$0.255 \pm 0.000$ & $1.31 \pm 0.01$ & 3.85 & 3 \\
Proposed $K{=}20$, $s{=}8$ (20\% dropout) & $1.68 \pm 0.00$ & $0.18 \pm 0.00$ & 132.5 & 2 &
$0.120 \pm 0.000$ & $1.21 \pm 0.01$ & 2.73 & 3 \\
\bottomrule
\end{tabular}
\end{table*}

Four observations follow from Table~\ref{tab:fullround}. First, the client
online cost of the proposed method is $0.12$\,s at $K{=}20$, about $45\%$
of one local training epoch and $4.3\times$ less than
Hi-SAFE, whose online phase ($0.52$\,s) is twice the local training time, in
3 rather than 8 communication rounds. Second, the server-side cost differs in
kind: the proposed method spends $1.4$\,s on robust decoding of every
Layer-1 and final opening (interpolation plus consistency check, Section~5.1),
whereas Hi-SAFE reconstructs each opening by summation in $0.72$\,s but
cannot complete the round if a single share is missing; the decoding cost is
the price of exact recovery under $2e+s \le d_{\min}-1$. Third, the offline
phase is where the client budget is spent, $1.7$\,s at $K{=}20$ and $8.0$\,s
at $K{=}8$, but this material is input-independent and is prepared during
idle periods; even so, it remains $3$--$15\times$ cheaper than the DN lower
bound for Hi-SAFE triples. Fourth, a $20\%$ dropout rate leaves the client
cost unchanged and slightly reduces the server decoding time, since erased
shares only shrink the interpolation system, confirming that dropout recovery
adds no per-round overhead within the decoding threshold. In the batched
implementation the largest feasible $K$ is fastest on every online column,
so the online-time crossover at intermediate $K$ reported in Section~G.3 is
specific to the scalar implementation. Error correction with $e>0$ follows the
per-coordinate latency of Table~\ref{tab:microbench_latency} and is not repeated at full scale.

\end{document}